%% file: main.tex
\documentclass[11pt,a4paper]{article}
\usepackage[a4paper,margin=21.5mm,headheight=14pt]{geometry}
\usepackage{mathptmx,amssymb,listings}
\usepackage[utf8]{inputenc}
\usepackage{graphicx}
\usepackage{xcolor}
\definecolor{Accent}{HTML}{0E547B}
\definecolor{Soft}{HTML}{327B9B}
\usepackage{amsmath,mathtools,booktabs,array,tabularx,longtable,multirow}
\usepackage{float,placeins,needspace,adjustbox}
\usepackage[font=small,labelfont=bf,skip=7pt]{caption}
\usepackage[super,comma,numbers,sort&compress]{natbib}
\usepackage{microtype}
\usepackage[compact]{titlesec}
\usepackage{fancyhdr}
\usepackage[hidelinks]{hyperref}
\usepackage{url}
\usepackage{enumitem}
\usepackage{lineno}
\setlist[itemize]{label=$\bullet$}
\setlist{nosep,topsep=3pt}
\titleformat{\section}{\large\bfseries\color{Accent}}{}{0pt}{}
\titleformat{\subsection}{\normalsize\bfseries\color{Accent}}{}{0pt}{}
\titleformat{\subsubsection}{\normalsize\itshape\bfseries}{}{0pt}{}
\titlespacing*{\section}{0pt}{14pt}{7pt}
\titlespacing*{\subsection}{0pt}{11pt}{5pt}
\hypersetup{pdftitle={Model-dependent effects of scientific investigation protocols on large language model agents evaluating fungal electrical patterns},pdfauthor={Jaeseok Kim and Anand Kumar Mishra}}
\begin{document}
\begin{center}
{\Large\bfseries\color{Accent}Model-dependent effects of scientific investigation protocols on\\[3pt]
large language model agents evaluating fungal electrical patterns}\par
\vspace{8pt}
{\large\bfseries Jaeseok Kim\textsuperscript{1,*}\qquad Anand Kumar Mishra\textsuperscript{2}}\par
\vspace{6pt}
{\small
\textsuperscript{1}Department of Industrial Engineering (DIEF), University of Florence, Florence, Italy\\[3pt]
\textsuperscript{2}Department of Mechanical, Materials and Aerospace Engineering,\\
West Virginia University, Morgantown, WV, USA\par}
\vspace{5pt}
{\small \textsuperscript{*}Correspondence: \href{mailto:jaeseok.kim@unifi.it}{jaeseok.kim@unifi.it}
\quad A.K.M.: \href{mailto:anand.mishra1@mail.wvu.edu}{anand.mishra1@mail.wvu.edu}\par}
\end{center}
\vspace{4pt}\hrule\vspace{11pt}
\input{sections/front}
\input{sections/introduction}
\input{sections/results}
\FloatBarrier
\input{sections/discussion}
\clearpage
\input{sections/methods}
\input{sections/declarations}

\clearpage
\setcounter{figure}{0}\setcounter{table}{0}
\renewcommand{\thefigure}{S\arabic{figure}}
\renewcommand{\thetable}{S\arabic{table}}
\renewcommand{\theHfigure}{supp.\arabic{figure}}
\renewcommand{\theHtable}{supp.\arabic{table}}
\input{appendix}
\end{document}

%% file: sections/front.tex
\section*{Abstract}
Recurrent electrical waveforms in fungal mycelia can resemble control signals or recording artifacts. We used this ambiguity to test how language model agents gather evidence before reaching a conclusion. We identified 69 source patterns across four recordings and compared each pattern with the other three recordings, yielding 207 cases. For each case, agents could request the results of six precomputed tests. We evaluated ten open-weight language models under two protocols (4,140 runs). The Ordinary protocol allowed agents to select tests and decide when to stop. The Scientific protocol also required explicit hypotheses, predictions, and updates. We measured both agreement with a predefined evidence rubric and whether the evidence acquired by the agent uniquely determined the reference level. Under the Scientific protocol, agreement rose by 14.0 percentage points for Qwen3.5-9B and 16.9 points for Qwen3.5-27B. Both models stopped prematurely less often and acquired sufficient evidence more often. For Qwen3.5-2B, observed agreement rose by 6.8 points (95\% bootstrap interval, $-1.0$ to $+14.5$), while evidence sufficiency fell by 29.5 points. Some models also failed more often to return a valid decision. These differences show why agreement, evidence sufficiency, and execution reliability should be evaluated separately. The rubric measures support for a claim within the benchmark and does not establish the biological origin of a waveform.

\section*{KEYWORDS}
Fungal electrophysiology; large language model agents; scientific investigation; evidence acquisition; benchmark; reference identifiability; tool use; reproducibility

%% file: sections/introduction.tex
\section*{INTRODUCTION}

Extracellular voltage recordings from fungal mycelia exhibit transient electrical fluctuations, including spike-like events and spike trains. These observations have motivated investigations into fungal sensing and the possible relationships between electrical activity, environmental responses, and physiological processes. Methods for detecting and characterizing fungal spikes have been developed to address the substantial variability of their waveforms and temporal dynamics \cite{Dehshibi2021}. Experimental studies have also reported electrical responses to mechanical and optical stimulation in living fungal materials \cite{Adamatzky2021}, and electrophysiological measurements from fungal mycelia have been incorporated into sensorimotor control systems for biohybrid robots \cite{Mishra2024}. Nevertheless, the physiological origin and functional significance of many observed electrical events remain uncertain. A recent review highlighted unresolved questions concerning fungal electrical signaling, recording conditions, and signal interpretation \cite{Buffi2025}. Further experimental work has emphasized the importance of controlling abiotic and environmental noise when measuring extracellular electrical fluctuations in fungal mycelia \cite{BuffiStimuli2025}. Consequently, the recurrence of an electrical waveform cannot, by itself, establish its biological origin or functional significance.

Deterministic signal-processing methods provide a reproducible basis for investigating these recordings. They can identify candidate events, extract and align waveforms, group similar events, and quantify their occurrence patterns. However, recurrent waveform shapes raise several distinct evidential questions. Does a similar waveform occur in another fungal recording? Are complete-detector matches depleted in no-fungi controls? Do shape-matched events exhibit consistent width and prominence characteristics? Does the source detector remain stable under predefined parameter perturbations? Do the observed events satisfy explicit checks for recording artifacts? How are detected occurrences distributed over time? These questions can be addressed through computational tests, but a sequential investigation additionally requires decisions about which evidence to acquire, how to interpret the observed results, and when to terminate the investigation. Once all measurements are available, a predefined deterministic rule can reproduce an operational evidence classification without an LLM. The question examined here is therefore not whether an LLM can replace signal processing or determine an unknown biological mechanism, but how reliably it navigates a fixed evidence environment when measurements are revealed sequentially.

Tool-using large language model (LLM) agents provide a framework for examining such evidence-seeking behavior. Rather than producing a single text response, these systems can select computational actions, inspect returned evidence, and determine subsequent steps. ChemCrow demonstrated the integration of LLMs with expert-developed chemistry tools \cite{Bran2024}. In biomedical research, Coated-LLM organized hypothesis generation and evaluation through specialized Researcher, Reviewer, and Moderator agents \cite{Xu2025}. More recently, Robin combined literature search, hypothesis generation, experimental planning, and data analysis in an iterative biological discovery workflow \cite{Ghareeb2026}. These studies demonstrate different approaches to integrating LLMs into scientific workflows. However, their results do not establish that adding explicit scientific scaffolding necessarily improves evidence acquisition or decision quality across different underlying models. Evaluating this question requires a controlled comparison in which the evidence environment and evaluation criteria remain fixed.

One approach to structuring scientific investigation is to make working hypotheses, prospective predictions, evidence interpretation, and subsequent updates explicit. The Hypothesis Evolution Protocol (HEP), recently proposed as an auditable framework for LLM-based scientific investigation, formalizes related hypothesis--test--evidence--belief operations \cite{Takahara2026}. This principle motivates our comparison, although our study does not implement the complete HEP framework or claim autonomous hypothesis discovery. Instead, we ask whether requiring an explicit hypothesis--prediction--test--update procedure changes evidence acquisition, stopping behavior, and final decisions when the underlying model and available evidence are held fixed. Importantly, additional scientific structure also introduces procedural and structured-output requirements that may be difficult for some models to execute. The comparison therefore evaluates the complete scaffolded interaction protocol, rather than isolating an internal reasoning capability or the effect of any single scaffold component. This distinction motivates evaluating the investigation process alongside final-answer agreement.

To examine these questions, we separated deterministic fungal signal analysis from LLM-driven evidence investigation (Figure~\ref{fig:study-design}). A fixed analysis pipeline produced 69 frozen, band-qualified source-pattern instances from four fungal electrical recordings. Each source pattern was evaluated against the other three recordings, yielding 207 source--target investigation cases. Six precomputed evidence tests (T1--T6) characterized cross-recording waveform-shape evidence, no-fungi control specificity, width and prominence consistency, source-detector robustness, tested artifact risk, and temporal consistency. A predefined hierarchy mapped the complete evidence state to four operational reference levels (L0--L3). These levels served as benchmark references rather than independently established biological labels. We compared Ordinary and Scientific investigation protocols across ten open-weight LLMs, using identical model weights, investigation cases, evidence measurements, available tests, and final reference criteria within each model. The Scientific protocol additionally required explicit hypotheses, predictions, uncertainty statements, and evidence-based updates. Across 4,140 agent runs, we evaluated final reference agreement together with reference identifiability, evidence acquisition, premature voluntary stopping, and structured execution failures. The results revealed model-dependent effects: improvements in final agreement and evidential sufficiency occurred together in some models, whereas other models showed limited benefits, execution difficulties, or improved agreement without sufficient acquired evidence. These findings demonstrate the importance of evaluating evidence sufficiency and execution reliability alongside final reference agreement when assessing scientific-agent protocols.

%% file: sections/results.tex
\section*{RESULTS}

\subsection*{Four fungal recordings yielded 207 fixed investigation cases}

\begin{figure}[!htbp]
\centering
\includegraphics[width=\linewidth,height=.57\textheight,keepaspectratio]{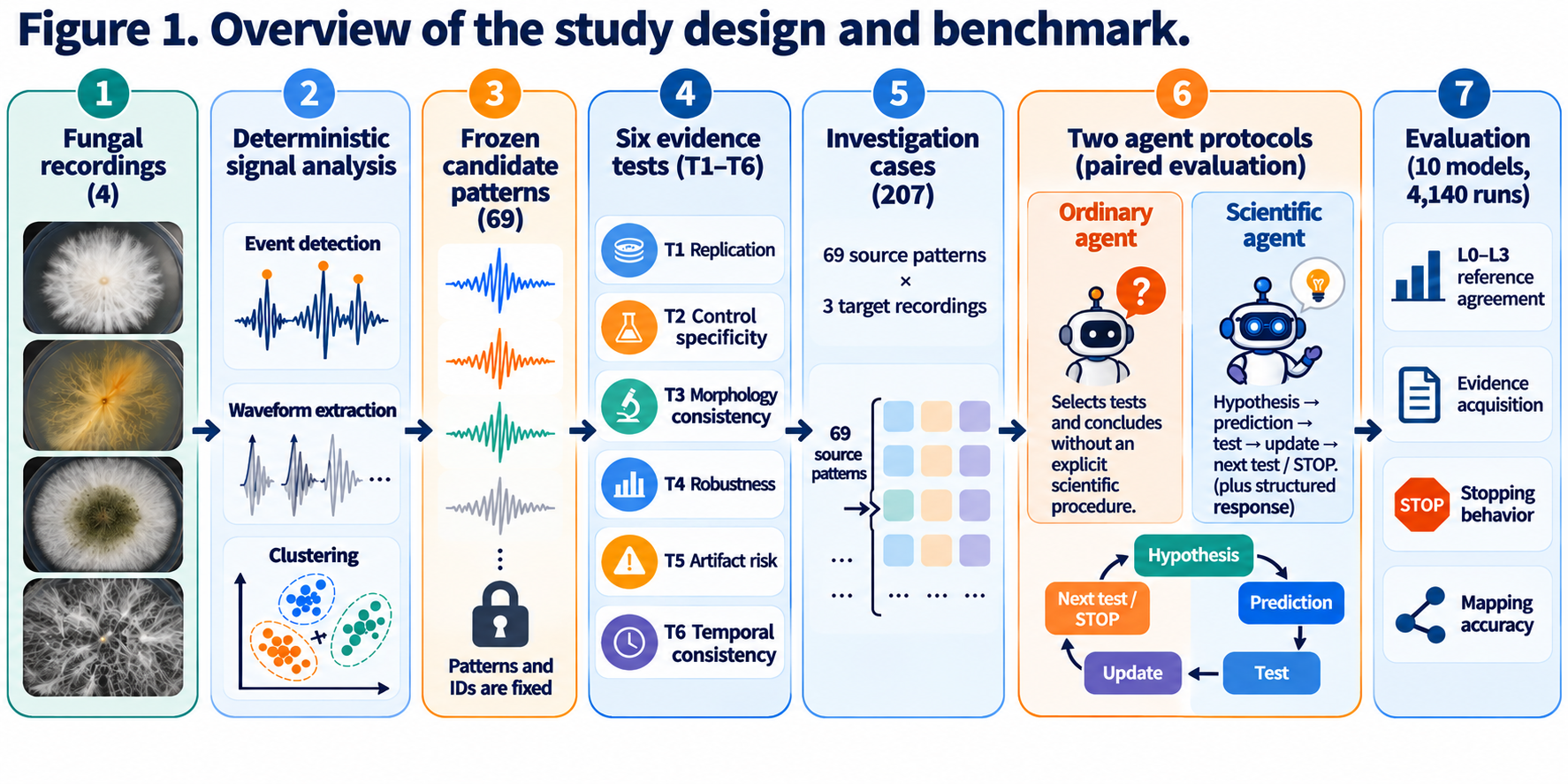}
\caption{Overview of the fixed benchmark and agent evaluation. Four fungal recordings yielded 69 frozen, band-qualified source-pattern instances, each compared with three other recordings to generate 207 source--target cases. Six evidence scores were calculated before agent evaluation. Ten open-weight LLMs investigated all cases under Ordinary and Scientific protocols (4,140 runs; 2,070 matched comparisons). The scientific condition added explicit hypothesis--prediction--test--update steps and additional structured-response requirements. The fungal images and waveform icons are illustrative. They do not document the specimens or time series used in the benchmark.}
\label{fig:study-design}
\end{figure}

We first established a fixed set of cases to examine how language-model agents use scientific evidence (Figure~\ref{fig:study-design}). A deterministic analysis detected electrical events in four fungal recordings, extracted their waveforms, and grouped events with similar shapes. Candidate patterns that met predefined selection criteria were retained, and the resulting pattern definitions were fixed before any agent evaluation. This produced 69 band-qualified source-pattern instances. Here, an instance means a detector-defined waveform candidate from a specific recording and amplitude-prominence band; it is not an independently verified biological signal or an independent fungal specimen.

Each of the 69 source patterns was then evaluated in each of the other three recordings. For example, a pattern detected in recording A could be investigated in recordings B, C, and D. The same pattern evaluated in three different target recordings counted as three separate cases. This procedure generated 69 $\times$ 3 = 207 fixed source--target investigation cases across 12 directed recording pairs. The candidate patterns, evidence calculations, and case identities were all fixed before comparisons between agent protocols. Seven recordings collected without fungi were also used for control-related calculations.

\begin{figure}[!htbp]
\centering
\includegraphics[width=\linewidth,height=.57\textheight,keepaspectratio]{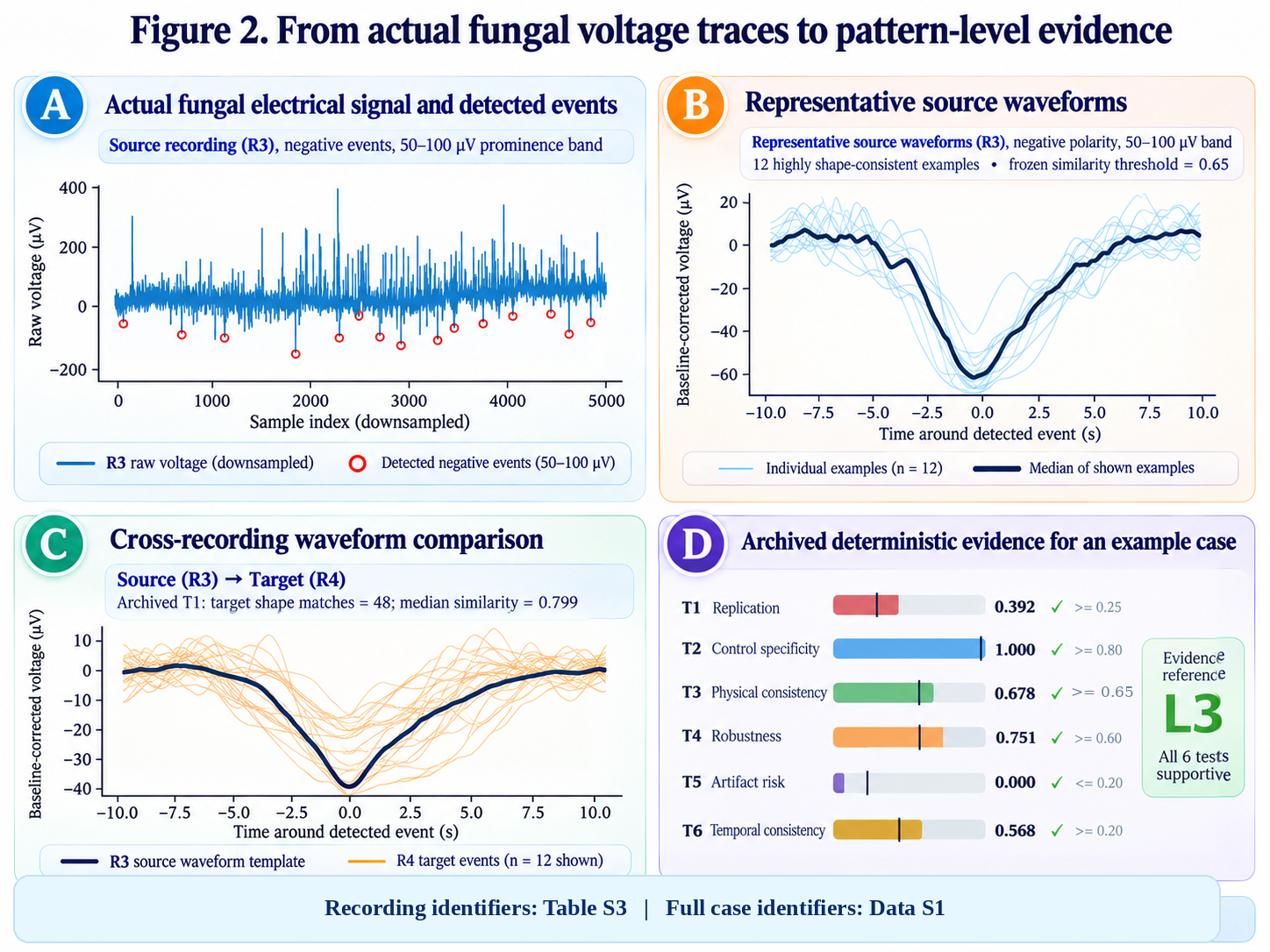}
\caption{Examples of fungal electrical recording and candidate-waveform analysis, together with an archived source--target evidence assessment. The six numerical evidence scores in panel D correspond to one fixed investigation case. Panels A--C illustrate voltage and waveform analysis; panel D reports scores from a fixed case. Identity of the plotted waveform events with that archived case is not established by this figure.}
\label{fig:casebank}
\end{figure}

Figure~\ref{fig:casebank} shows waveform-analysis illustrations together with numerical results from an archived investigation case; the illustrated waveform panels have not been independently reconciled with that exact case. In the displayed negative-polarity example, the source pattern belongs to the 50--100~$\mu$V prominence range. Its archived cross-recording waveform score was 0.392, exceeding the supportive threshold of 0.25; its width-and-prominence consistency score was 0.678, exceeding the threshold of 0.65. The remaining four evidence tests also met their predefined criteria, so this case was assigned the operational reference L3. The classification expresses the benchmark's evidence criteria, not proof that a biological signal mechanism has been identified.

\subsection*{Six tests measured different aspects of the evidence}

\begin{figure}[!htbp]
\centering
\includegraphics[width=\linewidth,height=.57\textheight,keepaspectratio]{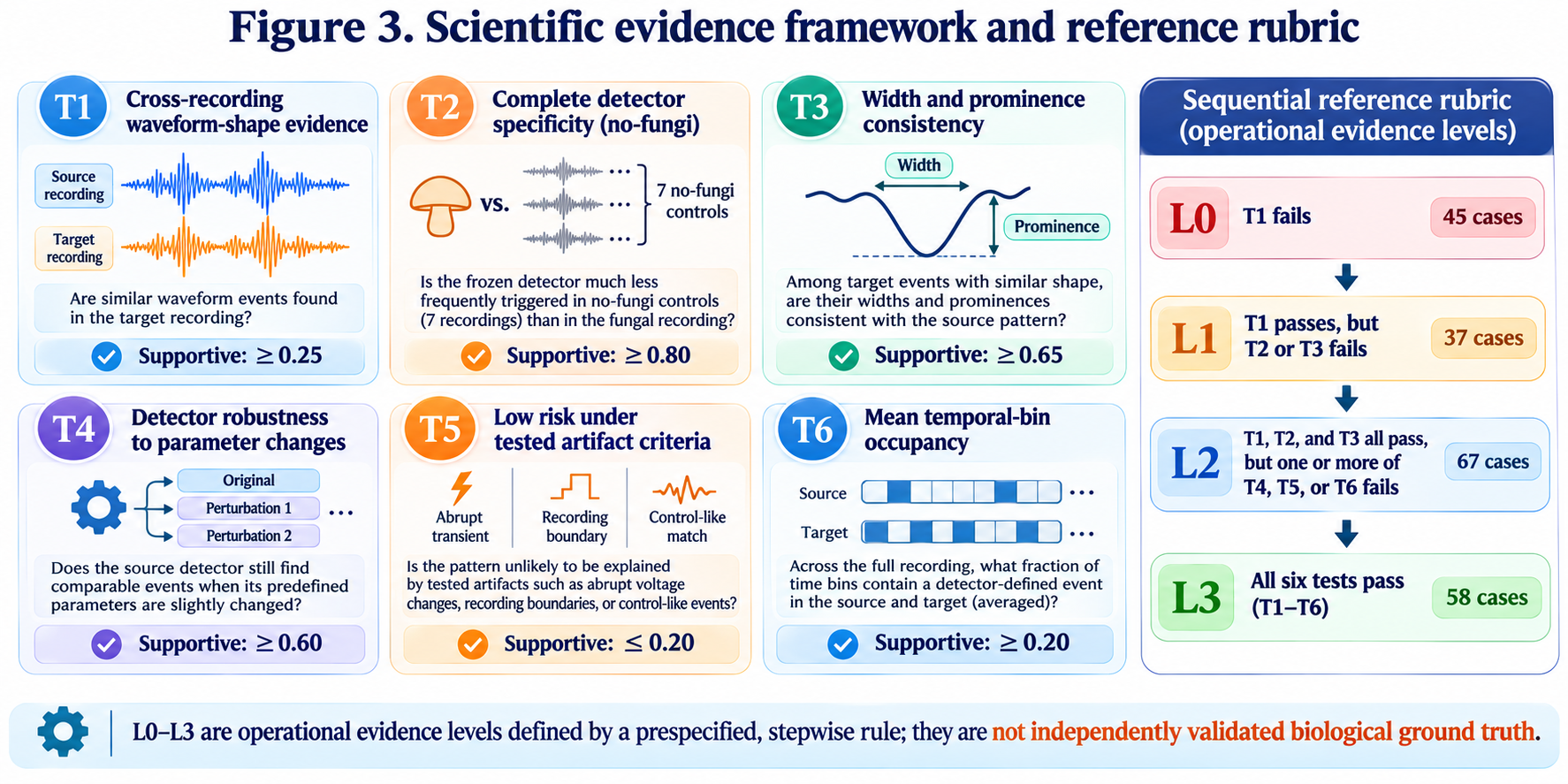}
\caption{Six predefined evidence tests and the corresponding four-level operational reference. L0 denotes an unsupportive T1 result; L1 denotes supportive T1 with incomplete support from T2--T3; L2 denotes support from T1--T3 with at least one unsupportive T4--T6 test; L3 requires all six tests to be supportive. These are benchmark evidence levels, not validated biological states.}
\label{fig:rubric}
\end{figure}

The purpose of the six evidence tests was to distinguish visually similar waveforms from patterns supported by additional predefined measurements (Figure~\ref{fig:rubric}). For each source--target case, the tests were calculated before the agents were run; an agent could see a numerical result only after requesting that test.

The first three tests addressed whether an apparent pattern match was meaningful within the benchmark. T1 asked whether events with a similar waveform shape occurred in the target recording. Its numerical score combined the relative occurrence rate, the similarity of the matched waveforms, and the proportion of target time intervals containing a match. T2 then applied the full frozen pattern detector, including waveform shape, event width, and prominence, to the seven no-fungi recordings. It measured how much less often the pattern was detected in those controls than in the fungal source recording. T3 examined target events already selected for waveform similarity and asked a separate question: were their widths and prominences also compatible with those of the source pattern? In other words, a similar-looking waveform did not automatically satisfy T3. Because T1 combined several scores under a relatively permissive threshold, one qualifying shape match could be sufficient for a supportive T1 outcome; it did not necessarily establish repeated detection of multiple target events.

The remaining tests examined the reliability and distribution of detected events. T4 measured whether the source detector continued to find comparable events when predefined detection thresholds and event ranges were changed slightly. T5 tested specific artifact indicators, including large or abrupt voltage changes, recording boundaries, and waveform matches in no-fungi controls; a lower T5 score indicated less risk under these definitions. T6 measured the fraction of predefined time intervals containing a full-detector event in each recording and averaged those fractions across the source and target. It did not establish that events occurred at corresponding times in the two recordings. A supportive T5 result excluded only the specific artifact indicators that were checked, not all possible recording artifacts.

Each score was classified as supportive or unsupportive according to a threshold set before agent evaluation. The benchmark used these six yes/no outcomes to assign four reference levels in a stepwise manner. A case was L0 if it failed T1. If T1 was supportive but either T2 or T3 was not, the case was L1. A case that passed T1--T3 but failed at least one of T4--T6 was L2. Only cases that passed all six tests were L3. Thus, L3 represents full support under this particular rule, not independently verified biological origin.

Of the 207 cases, 45 failed T1 and were classified as L0. Another 37 passed T1 but did not pass the complete T1--T3 stage (L1). The remaining 125 cases passed T1--T3: 67 failed at least one later test (L2), whereas 58 passed all six (L3). This progression explains the four reference groups more directly than separate lists of pass counts. Across all 207 cases, T2 and T5 were supportive in every case, so these two tests did not distinguish the final cases by their binary outcomes. For completeness, the individual supportive counts were T1: 162, T2: 207, T3: 125, T4: 87, T5: 207, and T6: 159 (out of 207 each). The counts do not imply independent biological validation. Furthermore, the same no-fungi recordings contributed to candidate filtering and T2 evaluation, rather than serving as a separate held-out control set.

The task assigned to an LLM was to choose which of these fixed results to request and then provide an L0--L3 decision. It did not analyze raw voltage data or perform new signal processing. Both agent conditions had access to the same six tests and case information. The Ordinary protocol used a simpler sequential test-selection procedure. The Scientific protocol additionally required explicit hypotheses, prospective predictions, interpretations of acquired evidence, and updates, together with more demanding structured responses. The full reference rule was disclosed during final judgment, but not during test selection. These choices isolate a comparison of two complete investigation protocols, rather than a test of biological discovery.

A deterministic evaluator supplied with all six test results can reproduce every reference label by construction. Separately, a retrospective analysis found subsets of the archived outcomes sufficient to determine all 207 labels using an average of 3.73 tests per case. That retrospective calculation used the complete reference rule and knowledge of the archived outcomes; it is not a prospectively executable agent or a directly matched performance competitor.

\subsection*{Scientific protocols changed reference agreement differently across models}

\begin{figure}[!htbp]
\centering
\includegraphics[width=\linewidth,height=.57\textheight,keepaspectratio]{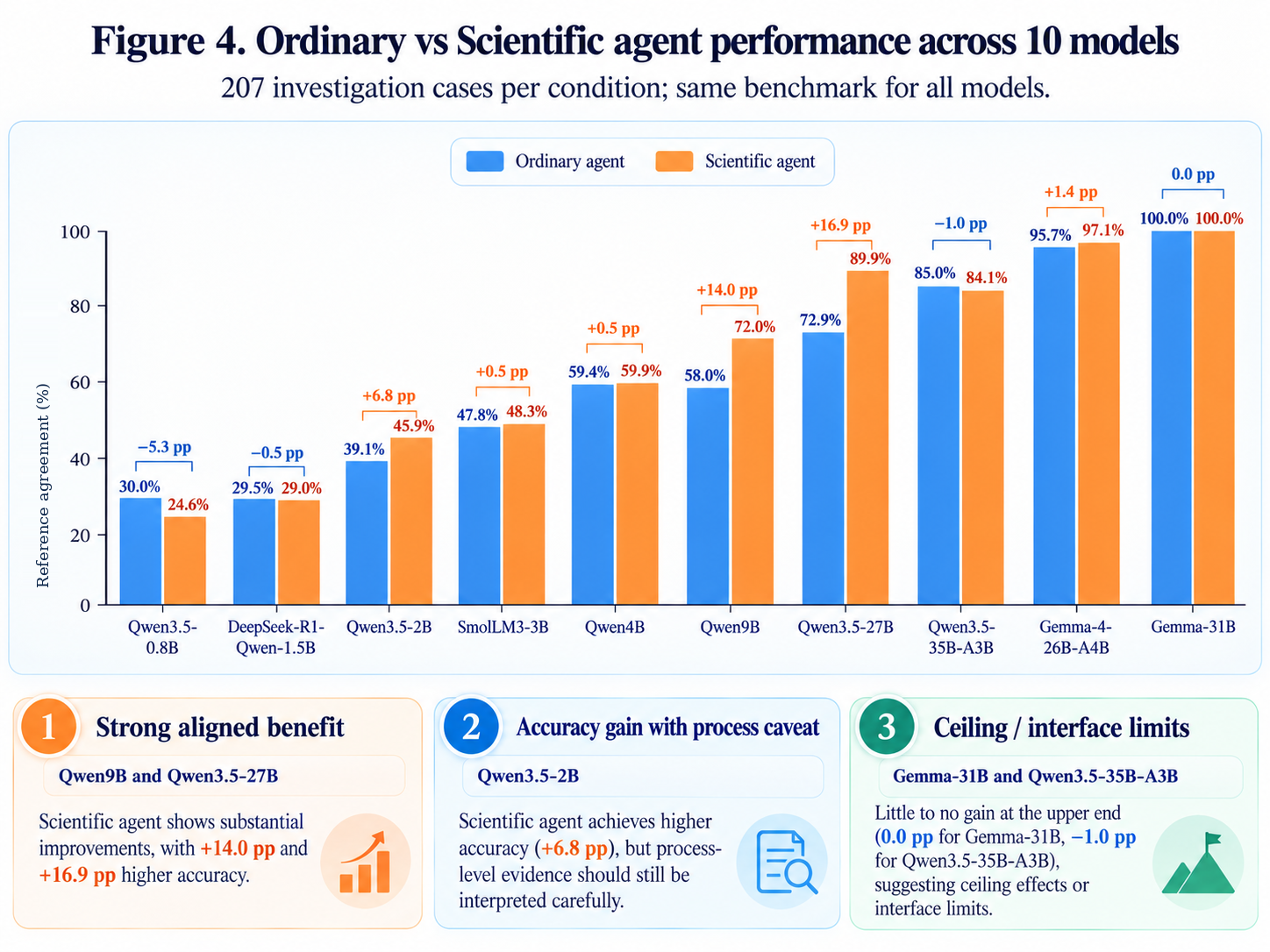}
\caption{Agreement with the operational L0--L3 reference for ten open-weight LLMs under Ordinary and Scientific protocols (207 cases per model and condition). Differences are percentage points; Table~\ref{tab:main-agreement} provides exploratory source-pattern bootstrap intervals.}
\label{fig:agreement}
\end{figure}

Each of ten open-weight language models investigated all 207 cases under both protocols, yielding 4,140 runs (2,070 matched Ordinary--Scientific comparisons). For each model, the recordings, precomputed evidence, available tests, and final reference rule were unchanged. We measured final agreement as the fraction of cases in which the agent's L0--L3 decision matched the predefined full-evidence reference (Figure~\ref{fig:agreement}; Table~\ref{tab:main-agreement}). This measures agreement with the benchmark rule, not accuracy against biological ground truth.

The Scientific protocol did not benefit every model. The largest increases were observed for Qwen3.5-9B, which rose from 58.0\% to 72.0\% (+14.0 percentage points), and Qwen3.5-27B, which rose from 72.9\% to 89.9\% (+16.9 percentage points). For Qwen3.5-9B, the Scientific protocol corrected 39 cases that Ordinary had missed but also introduced 10 new incorrect decisions. The corresponding numbers for Qwen3.5-27B were 46 corrected and 11 newly incorrect cases (Figure~\ref{suppfig:paired-changes}).

A paired source-pattern bootstrap gave exploratory 95\% confidence intervals of +6.8 to +21.3 percentage points for Qwen3.5-9B and +8.7 to +25.6 for Qwen3.5-27B. Exploratory source-pattern sign-flip comparisons with Holm correction gave adjusted $p<0.01$ for both effects. Each frozen source pattern contributed three correlated target cases, and multiple source patterns came from the same four recordings. Consequently, these statistics characterize the fixed benchmark and do not establish population-level effects across independent fungal cultures.

In contrast, Qwen3.5-0.8B decreased from 30.0\% to 24.6\% (-5.3 points), Qwen3.5-2B increased from 39.1\% to 45.9\% (+6.8 points), and most other changes were small. Gemma-4-31B-it remained at 100\% under both protocols. Table~\ref{tab:main-agreement} reports all ten model comparisons. The variation was not a simple increase in benefit with model size.

\begin{table}[H]
\centering
\caption{Agreement with the predefined operational reference across ten models. Each condition comprised 207 cases. Confidence intervals are exploratory 95\% source-pattern bootstrap intervals for the paired difference, retaining three target cases per frozen pattern.}
\label{tab:main-agreement}
\small
\setlength{\tabcolsep}{5.2pt}
\begin{tabular}{lrrrr}
\toprule
Model & Ordinary (\%) & Scientific (\%) & $\Delta$ (pp) & 95\% CI (pp) \\
\midrule
Qwen3.5-0.8B & 30.0 & 24.6 & -5.3 & [-15.5, +4.3] \\
DeepSeek-R1-Distill-Qwen-1.5B & 29.5 & 29.0 & -0.5 & [-9.7, +8.7] \\
Qwen3.5-2B & 39.1 & 45.9 & +6.8 & [-1.0, +14.5] \\
SmolLM3-3B & 47.8 & 48.3 & +0.5 & [-2.4, +3.9] \\
Qwen3.5-4B & 59.4 & 59.9 & +0.5 & [-6.3, +7.2] \\
Qwen3.5-9B & 58.0 & 72.0 & +14.0 & [+6.8, +21.3] \\
Qwen3.5-27B & 72.9 & 89.9 & +16.9 & [+8.7, +25.6] \\
Qwen3.5-35B-A3B & 85.0 & 84.1 & -1.0 & [-4.8, +2.9] \\
Gemma-4-26B-A4B-it & 95.7 & 97.1 & +1.4 & [0.0, +3.4] \\
Gemma-4-31B-it & 100.0 & 100.0 & 0.0 & [0.0, 0.0] \\
\bottomrule
\end{tabular}
\end{table}

\subsection*{The largest gains in L3 came with additional errors in L2}

We next checked whether the overall improvements were distributed across all four reference levels (Table~\ref{tab:levels}). They were not. For Qwen3.5-27B, correct decisions among the 58 fully supportive L3 cases increased from 13 to 56. However, among the 67 L2 cases, correct decisions decreased from 59 to 49. All 45 L0 cases were correct under both protocols, and L1 correct decisions increased from 34 to 36.

Qwen3.5-9B showed the same opposing trends: correct L3 decisions increased from 17/58 to 42/58, whereas L2 correct decisions decreased from 48/67 to 43/67. Its L1 count increased from 10/37 to 19/37, and L0 remained at 45/45. Therefore, improved overall agreement mainly reflected better identification of the most strongly supported cases under the benchmark rule; it did not mean that every type of case was classified more accurately.

\begin{table}[H]
\centering
\caption{Reference-level-specific correct decisions for the two largest observed aggregate agreement gains. Within each model, the four reference strata sum to 207 cases.}
\label{tab:levels}
\begin{tabular}{llrrr}
\toprule
Model & Reference & Cases & Ordinary correct & Scientific correct \\
\midrule
Qwen3.5-9B & L0 & 45 & 45 & 45 \\
Qwen3.5-9B & L1 & 37 & 10 & 19 \\
Qwen3.5-9B & L2 & 67 & 48 & 43 \\
Qwen3.5-9B & L3 & 58 & 17 & 42 \\
Qwen3.5-27B & L0 & 45 & 45 & 45 \\
Qwen3.5-27B & L1 & 37 & 34 & 36 \\
Qwen3.5-27B & L2 & 67 & 59 & 49 \\
Qwen3.5-27B & L3 & 58 & 13 & 56 \\
\bottomrule
\end{tabular}
\end{table}

\subsection*{Better evidence acquisition accompanied the strongest gains}

A correct final decision does not necessarily mean that the agent requested enough tests to determine that decision. We therefore asked a second question for each run: using only the results the agent had actually seen, was there still more than one possible reference level? We called the reference \emph{identifiable} only when every possible outcome of the unrequested tests would lead to the same L0--L3 level. A voluntary \texttt{STOP} before that point was counted as premature relative to the full benchmark rule.

For Qwen3.5-9B, the number of runs ending with an identifiable reference increased from 172/207 (83.1\%) to 197/207 (95.2\%). Premature voluntary stops decreased from 35 to 7, even though the mean number of tests requested fell from 5.59 to 4.96. In the 58 L3 cases, the model requested the temporal-occupancy test T6 in 33 Ordinary investigations and 54 Scientific investigations.

Qwen3.5-27B showed a similar pattern. Identifiable cases increased from 113/207 (54.6\%) to 205/207 (99.0\%), and premature voluntary stops fell from 94 to 2. The mean number of requested tests changed little (4.73 versus 4.94). Among the L3 cases, it requested the detector-robustness test T4 in 13 Ordinary investigations and all 58 Scientific investigations. These are observed associations between the protocol and investigation behavior; they do not prove that any individual test request caused the final improvement.

\begin{figure}[!htbp]
\centering
\includegraphics[width=\linewidth,height=.57\textheight,keepaspectratio]{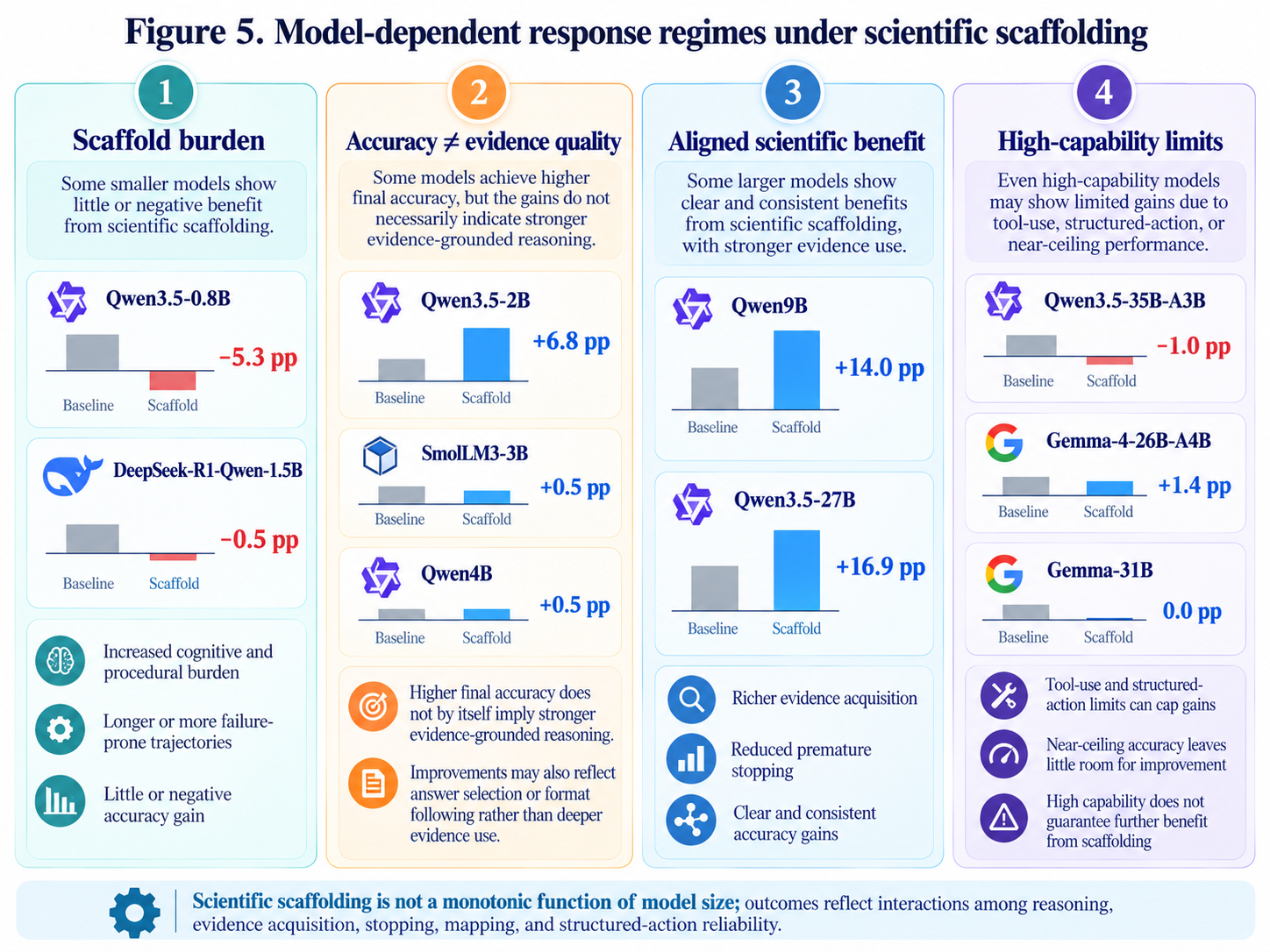}
\caption{Illustrative summary of contrasting model responses to the Scientific protocol. Groupings are descriptive interpretations, not statistically learned clusters, measured miniature-bar scales, or a ranking by model size. Measured evidence acquisition, stopping behavior, and execution failures are reported in Table~\ref{tab:process}.}
\label{fig:process}
\end{figure}

\begin{table}[H]
\centering
\caption{Evidence acquisition, reference identifiability, premature voluntary stopping, and persistent decision-format failures. These selected models illustrate the contrasting process responses. Table~\ref{supptab:process-all-models} reports all ten models.}
\label{tab:process}
\scriptsize
\setlength{\tabcolsep}{4.5pt}
\begin{tabular}{llrrrr}
\toprule
Model & Condition & Mean tests & Identifiable cases & Early STOP & Format failures \\
\midrule
Qwen3.5-2B & Ordinary & 2.61 & 79 & 128 & 0 \\
Qwen3.5-2B & Scientific & 1.61 & 18 & 138 & 57 \\
Qwen3.5-9B & Ordinary & 5.59 & 172 & 35 & 0 \\
Qwen3.5-9B & Scientific & 4.96 & 197 & 7 & 7 \\
Qwen3.5-27B & Ordinary & 4.73 & 113 & 94 & 0 \\
Qwen3.5-27B & Scientific & 4.94 & 205 & 2 & 0 \\
Qwen3.5-35B-A3B & Ordinary & 5.82 & 205 & 2 & 3 \\
Qwen3.5-35B-A3B & Scientific & 5.35 & 197 & 6 & 20 \\
Gemma-4-31B-it & Ordinary & 4.91 & 207 & 0 & 0 \\
Gemma-4-31B-it & Scientific & 4.91 & 207 & 0 & 0 \\
\bottomrule
\end{tabular}
\end{table}

\subsection*{Qwen3.5-2B improved final agreement without sufficient acquired evidence}

Qwen3.5-2B illustrates why the final score and the investigation process must be evaluated separately. Its final reference agreement increased from 81/207 (39.1\%) to 95/207 (45.9\%), but the number of runs with an identifiable reference decreased from 79/207 (38.2\%) to 18/207 (8.7\%). The model requested fewer tests on average (2.61 versus 1.61), stopped before identifiability more often (128 versus 138 cases), and had more persistent structured-decision failures (0 versus 57 cases).

Matching each final decision with the tests disclosed during that run showed that 85 of its 95 correct Scientific decisions (89.5\%) were made while more than one reference level remained possible. Under Ordinary, this occurred in 49 of 81 correct decisions (60.5\%, Figure~\ref{suppfig:qwen2b-identifiability}). The model's answer matched the full-evidence reference in those 85 cases, but the evidence it had requested was insufficient to determine that reference uniquely. This does not prove that the model guessed or invented evidence. It shows why a higher final score cannot, on its own, establish a better-supported investigation.

\subsection*{Execution failures and ceiling performance limited other models}

The additional Scientific response requirements were associated with execution problems in some models. For Qwen3.5-35B-A3B, reference agreement changed only from 85.0\% to 84.1\%, but persistent structured-decision failures increased from 3 to 20 cases and identifiable references decreased from 205 to 197. Its paired outcomes included 166 cases correct under both protocols, 23 incorrect under both, 10 correct only under Ordinary, and 8 correct only under Scientific.

Persistent decision failures also increased from 0 to 83 for SmolLM3-3B and from 30 to 89 for DeepSeek-R1-Distill-Qwen-1.5B, although their overall agreement changed little. Such failures are part of the complete Scientific protocol comparison, which changed output requirements as well as the explicit investigation steps; the present experiment cannot separate their individual contributions. At the other extreme, Gemma-4-31B-it achieved 207/207 reference agreement and identifiable references under both protocols, leaving no headroom for improvement on these measures.

Together, these results show that the effect of requiring a more explicit investigation procedure was model dependent. Improvements in final agreement sometimes coincided with more complete evidence acquisition, but sometimes did not. This conclusion concerns a fixed, operational evidence benchmark rather than a new biological interpretation of fungal signaling.

%% file: sections/discussion.tex
% iScience Research Article — DISCUSSION and Limitations of the study.
% Designed to follow the frozen 23 Nov 2026 RESULTS section.
% This is a section file for \input{DISCUSSION.tex}, not a standalone document.

\section*{DISCUSSION}

This study examined whether explicit scientific scaffolding changes how large language model (LLM) agents investigate fixed evidence from fungal electrical recordings. Holding the underlying model, investigation cases, numerical tests, and final reference rule constant within each comparison revealed markedly model-dependent responses. The Scientific protocol increased agreement with the operational reference by 14.0 and 16.9 percentage points for Qwen3.5-9B and Qwen3.5-27B, respectively, but had limited or adverse effects in several other models. More importantly, the results distinguished two outcomes that are often conflated: producing a reference-consistent answer and acquiring enough evidence to justify that answer under a predefined rule. This distinction, rather than a claim of newly discovered fungal physiology, is the central contribution of the benchmark.

The largest improvements were accompanied by changes in observable investigation behavior. For Qwen3.5-9B, reference identifiability increased from 83.1\% to 95.2\% while premature voluntary stops declined from 35 to 7 cases; the mean number of acquired tests decreased. For Qwen3.5-27B, identifiability increased from 54.6\% to 99.0\%, with premature stops declining from 94 to 2 and little change in mean test count. The Scientific protocol was also associated with more frequent acquisition of T6 by Qwen3.5-9B and T4 by Qwen3.5-27B in L3 cases. These observations suggest that the gains were associated with more selective completion of the evidence needed by the benchmark, rather than indiscriminately requesting more tests. However, they are trajectory-level associations, not proof that any particular hypothesis, prediction, or update field caused an improvement.

The reference-level analysis further qualifies the aggregate gains. Qwen3.5-27B improved from 13/58 to 56/58 correct L3 decisions, while its correct L2 decisions fell from 59/67 to 49/67; Qwen3.5-9B showed the same direction of change in both strata. Thus, better overall agreement did not mean uniformly better classification. The scaffolded protocol was especially associated with recovering cases requiring the complete supportive evidence chain, but this benefit coexisted with additional errors at an intermediate reference level. Reporting only aggregate agreement would conceal this trade-off.

Qwen3.5-2B provides a more fundamental counterexample to answer-only evaluation. Although its final agreement increased from 39.1\% to 45.9\%, reference identifiability decreased from 38.2\% to 8.7\%. Of its 95 correct Scientific decisions, 85 (89.5\%) were made when the acquired tests still permitted more than one operational reference level. These decisions were retrospectively correct, but the observed evidence did not uniquely determine their labels. This is not evidence that the model fabricated a result or necessarily guessed: it is a precise statement about what could be inferred from the information actually disclosed. Reference identifiability therefore complements final agreement without relying on a subjective judgment of the agent's written rationale. Conversely, a reference may be identifiable while an agent still maps the evidence to an incorrect label or fails to produce a valid decision; evidence acquisition and decision execution remain separate requirements.

Additional structure also imposed an execution burden. The Scientific condition required prospective predictions, explicit hypotheses and updates, and more demanding structured outputs. Qwen3.5-35B-A3B showed an increase in persistent structured decision failures from 3 to 20 cases with a small decline in agreement, whereas several smaller models experienced still larger failure increases. Such results do not demonstrate that scientific reasoning is intrinsically harmful to these models: the intervention changed the complete interaction protocol, including its output contract. At the opposite extreme, Gemma-4-31B-it achieved complete reference agreement and identifiability under both conditions, leaving no measurable headroom on these endpoints. Together, these outcomes argue against treating scaffolding as a model-independent improvement or assuming that its benefit increases monotonically with model size.

The methodological value of this benchmark lies in separating deterministic measurement from sequential evidence navigation. Existing tool-using scientific systems have demonstrated ways of integrating language models with specialized computational tools and multi-agent workflows \cite{Bran2024,Xu2025,Ghareeb2026}; auditable hypothesis-and-evidence protocols offer a related motivation \cite{Takahara2026}. Our study asks a narrower question: what changes when the investigative instructions are altered while the casebank and numerical evidence remain fixed? The agents did not discover new waveform classes, perform additional biological experiments, or improve the underlying detector. Nor were they expected to outperform a fully informed deterministic evaluator. Given all six test outcomes, that evaluator reproduces the operational reference by definition. Similarly, the post hoc reconstruction requiring a mean of 3.73 selected tests per case used the archived outcomes and full hierarchy; it describes post hoc evidence sufficiency, not a prospectively executable, condition-matched competitor. The agents instead operated under sequential evidence disclosure, making their test choices, stopping behavior, and response validity meaningful objects of evaluation.

These findings support evaluating scientific-agent protocols with a set of complementary endpoints: final reference agreement, whether the acquired evidence identifies a unique reference, which tests were selected, whether stopping was voluntary and premature relative to the rubric, and whether the agent produced executable structured actions. This framework makes failures interpretable without equating benchmark compliance with biological discovery. It also identifies a practical design priority: scientific scaffolds should be tested for compatibility with the models and interfaces that must execute them, rather than judged solely by whether their instructions resemble a scientific method. The supported conclusion is therefore bounded but informative: explicit scaffolding can improve evidence navigation for some LLMs, while increased final agreement alone is insufficient to establish a better-supported investigation.

\subsection*{Limitations of the study}

First, the evidence bank was derived from four fungal electrical recordings and seven no-fungi controls. Although 69 band-qualified source-pattern instances generated 207 paired source--target cases, these cases are not independent biological replicates: patterns share recordings and each source pattern is reused across three targets. Source-pattern-level resampling preserves the latter dependence but cannot fully account for dependence among patterns from the same recordings. The reported uncertainty intervals and paired tests consequently describe exploratory variation within this benchmark, not population-level effects across fungal cultures, acquisition systems, or laboratories.

Second, the L0--L3 references are operational labels derived from a predefined hierarchy of six computational tests, not independently verified biological states. The evidence criteria are useful for testing sequential investigation but do not establish electrophysiological mechanism or biological causation. In particular, T1 can be supportive with a qualifying target waveform-shape match, and T6 summarizes mean temporal occupancy across source and target recordings rather than requiring independent temporal consistency in both. T5 tests only the implemented artifact definitions. The same seven no-fungi controls contributed to earlier candidate selection and later evidence evaluation; they were not a held-out validation set. Moreover, T2 and T5 were supportive for all 207 retained cases, limiting their discriminatory value. The highest operational level should therefore not be read as proof that a pattern is genuinely fungal rather than artifactual.

Third, the evaluation protocol shapes the interpretation of both stopping and correctness. Agents were given individual test descriptions and thresholds during acquisition, but the complete reference hierarchy was disclosed only at final judgment. A stop labeled ``premature'' is therefore premature relative to the subsequently applied rubric, not necessarily a violation of an explicit acquisition-stage rule. The required final categorical L0--L3 response also provided no insufficient-evidence or abstention option; a correct but underidentified decision need not represent a knowingly unsupported scientific claim. The six tests were read-only, had no assigned monetary or experimental costs, and could not be supplemented by new measurements. Consequently, fewer requested tests do not establish reduced computational expense or efficient laboratory experimentation.

Finally, the Ordinary--Scientific contrast was a comparison of complete interaction protocols, not an ablation of individual reasoning components. Differences in output-schema complexity and generation or repair burden were intertwined with the explicit hypothesis--prediction--test--update procedure. Each model--case--condition combination was evaluated once using deterministic decoding, so the study does not estimate variation across repeated stochastic runs, prompt paraphrases, checkpoint revisions, or alternative agent implementations. Independent recordings and controls, matched-interface ablations, prospective acquisition under known test costs, and externally established biological outcomes would be needed to assess broader generalizability and biological validity.

%% file: sections/methods.tex
\section*{Methods}

\subsection*{Key resources table}
\begingroup
\footnotesize
\setlength{\LTleft}{0pt}\setlength{\LTright}{0pt}
\begin{longtable}{p{0.28\textwidth}p{0.22\textwidth}p{0.42\textwidth}}
\toprule
REAGENT OR RESOURCE & SOURCE & IDENTIFIER \\
\midrule
\endfirsthead
\toprule REAGENT OR RESOURCE & SOURCE & IDENTIFIER \\ \midrule
\endhead
\multicolumn{3}{l}{\textit{Experimental models and source data}}\\
Four fungal electrical recordings & Existing experimental recordings & \texttt{S1\_D\_5hr}; \texttt{S1\_D7}; \texttt{B1\_D1}; \texttt{B1\_D7}; raw files and DOI: unverified\\
Seven no-fungi controls & Existing experimental recordings & Seven control files; original identifiers and release: unverified\\
Fungal mycelium / experimental interface & Previous acquisition work \cite{Mishra2024} & Biological identity, date, substrate, plate and electrode correspondence of four files: unverified\\
\addlinespace
\multicolumn{3}{l}{\textit{Analysis archive and code}}\\
Frozen source-pattern bank & This study & 69 band-qualified instances; V7.23A pattern manifests; release/DOI: no verified identifier\\
Cross-recording casebank & This study & Data S1; 207 cases, six fixed tests; final hash/DOI: no verified identifier\\
Open-weight LLM outcomes & This study & Data S2; 4,140 run records; final hash/DOI: no verified identifier\\
Ordinary / Scientific code and schemas & This study & V7.23A candidate software, prompts, JSON schemas; commit/DOI: no verified identifier\\
\addlinespace
\multicolumn{3}{l}{\textit{Software and algorithms}}\\
Python, NumPy, SciPy & Open-source scientific Python \cite{Virtanen2020} & Installed versions and environment manifest: unverified\\
scikit-learn & scikit-learn project \cite{Pedregosa2011} & MiniBatch k-means, DBSCAN, OPTICS, agglomerative clustering, PCA; version: unverified\\
PyTorch / Transformers & Open-source model inference libraries & Installed revisions, CUDA runtime and accelerator allocations: unverified\\
Ten locally executed model checkpoints & Model publishers & Qwen3.5-0.8B, -2B, -4B, -9B, -27B, -35B-A3B; DeepSeek-R1-Distill-Qwen-1.5B; SmolLM3-3B; Gemma-4-26B-A4B-it, -31B-it; exact immutable revisions: unverified\\
Evaluation and bootstrap scripts & This study & Paired 69-pattern analysis; analysis seed 20261109; public release: no verified identifier\\
\bottomrule
\end{longtable}
\endgroup

\subsection*{Experimental model and subject details}
This article evaluates computational agents applied to existing fungal extracellular voltage recordings. It did not recruit human participants, conduct vertebrate-animal experiments, or acquire new biological recordings as part of the reported AI-agent comparison. The original fungal electrophysiology platform and mycelium-electrode interface were described in a prior study \cite{Mishra2024}; however, the identity of the specific culture, plate, electrode preparation, growth day, acquisition date, and control pairing associated with each of the four selected files has not yet been established from the available file-level provenance.

The archive does not resolve the number of independent cultures or the correspondence between recording files, growth conditions, and electrode configurations. We therefore treat the four files as recording units. The sampling rate below describes the setting used for analysis.

\subsection*{Method details}

\subsubsection*{Experimental recordings and no-fungi controls}

We analyzed four fixed extracellular fungal electrical recordings, denoted \texttt{S1\_D\_5hr}, \texttt{B1\_D1}, \texttt{S1\_D7}, and \texttt{B1\_D7}. Each recording served as a source for candidate-pattern discovery and, for patterns discovered from another recording, as a distinct target for cross-recording evaluation. Seven no-fungi recordings were included as control measurements for candidate-quality filtering and subsequent evidence evaluation. The recording set and controls were fixed before the Ordinary--Scientific agent comparison; agent performance was not used to select recordings, controls, or candidate patterns.

All files were processed using a configured sampling frequency of

\[
f_s=10~\mathrm{Hz},
\]

corresponding to a sampling interval of \(0.1~\mathrm{s}\). The second CSV column contained the recorded signal. Because the meaning of the first column was not consistent across the historical recording files, it was not treated as a common elapsed-time axis. Instead, time was reconstructed as

\begin{equation}
t_n=\frac{n}{f_s},
\qquad
n=0,\ldots,N_r-1,
\end{equation}

for each recording \(r\). Nonfinite signal samples, when present, were replaced by linear interpolation between finite samples. Input-file hashes, sampling-rate checks, and recording durations were retained in the deterministic audit trail. Signal amplitudes were interpreted in the microvolt units used by the locked analysis configuration.

\subsubsection*{Signal preprocessing and polarity-specific event detection}

Let \(x_r[n]\) denote the recorded voltage series from recording \(r\). Slow baseline variation was estimated using a 30-s median filter,

\begin{equation}
\widehat b_r[n]
=
\operatorname{MedianFilter}_{30\,\mathrm{s}}
\left(x_r[n]\right),
\end{equation}

and the baseline-corrected signal was smoothed using a 1.1-s uniform moving-average filter,

\begin{equation}
y_r[n]
=
\operatorname{UniformFilter}_{1.1\,\mathrm{s}}
\left(
x_r[n]-\widehat b_r[n]
\right).
\end{equation}

At 10 Hz, the implementation used a 301-sample median-filter window and an 11-sample smoothing window, with nearest-value boundary handling.

Event detection used established functions from the SciPy scientific-computing library \cite{Virtanen2020}. Positive and negative candidate events were analyzed separately. Positive events were detected by applying \texttt{scipy.signal.find\_peaks} to \(y_r[n]\), whereas negative events were detected from \(-y_r[n]\). The minimum separation between detected peaks was 1 s and the configured peak-width range was 0.05--60 s. Peak width was measured at half prominence using \texttt{scipy.signal.peak\_widths}. Event polarity was retained throughout the pipeline; positive and negative events were never pooled into the same pattern class.

The final benchmark used 19 mutually exclusive prominence bands,

\begin{equation}
\mathcal B=
\{
[50,100),
[100,150),
\ldots,
[900,950),
[950,1000]
\}
~\mu\mathrm{V}.
\end{equation}

The upper endpoint was included only in the final interval. For each band, candidate peaks were first detected using its lower prominence boundary and subsequently retained only when their measured prominence fell inside the corresponding interval. The same band definition was used for fungal source recordings, fungal target recordings, and no-fungi controls.

The choice to define waveform candidates by amplitude and prominence follows the general event-detection approach used in fungal electrophysiology \cite{Dehshibi2021,Schyck2024}; the particular 19 bands and their numerical boundaries were designed for this benchmark, not inherited as published biological thresholds. The final 19-band procedure did not derive its peak-detection threshold from no-fungi recordings. Control recordings were instead used in subsequent candidate-quality and evidence calculations. Each prominence band, recording, and polarity constituted a separate discovery setting.

\subsubsection*{Waveform extraction and representation}

For every detected event, a waveform window centered on the peak was extracted from the preprocessed residual signal. Candidate discovery considered waveform windows of

\[
2,\;4,\;8,\;12,\;\mathrm{and}\;20~\mathrm{s}.
\]

Events whose windows extended beyond the recording boundary were excluded.

Within each waveform window, a local offset was removed using the median of samples from the first and final 10\% of the window. The corrected waveform was then linearly resampled to 128 equally spaced points.

Four predefined waveform representations were considered:

\begin{enumerate}
    \item conventional \(z\)-score normalization;
    \item robust \(z\)-score normalization based on the median and median absolute deviation;
    \item amplitude normalization; and
    \item the first derivative of the robustly normalized waveform.
\end{enumerate}

Represented waveforms were mapped to correlation, cosine, or Euclidean feature spaces and subsequently projected by principal component analysis (PCA) \cite{JolliffeCadima2016}. For correlation-space features, waveforms were mean-centered and normalized to unit Euclidean norm. Cosine-space features were normalized without mean centering, whereas Euclidean-space features were retained without this normalization before PCA. Negative-polarity waveforms were orientation-adjusted for numerical feature comparison while their original polarity labels and stored waveforms remained explicit.

\subsubsection*{Unsupervised discovery of candidate waveform patterns}

The discovery stage used established unsupervised methods rather than introducing a new clustering algorithm. Time-series clustering methods and their choices have been surveyed elsewhere \cite{Aghabozorgi2015}. Available clustering algorithms were MiniBatch \(k\)-means \cite{Sculley2010}, DBSCAN \cite{Ester1996}, OPTICS \cite{Ankerst1999}, and agglomerative clustering (of which Ward's method is a classical example \cite{Ward1963}). These algorithm families were accessed through scikit-learn \cite{Pedregosa2011}; the clustering settings and the rules for selecting and freezing candidate patterns were specific to this study.

For each recording, polarity, and prominence band, the fixed baseline configuration used MiniBatch \(k\)-means with \(z\)-score waveform representation, correlation-space features, an 8-s waveform window, eight-dimensional PCA representation, and four clusters.

A separate random-search discovery condition sampled configurations from the same prespecified \texttt{medium} search space. The procedure targeted ten valid configurations per discovery setting, allowed a bounded number of retries when invalid configurations were sampled, and used the fixed pseudorandom seed 20260723. Only the baseline and random-search discovery procedures were executed in the final benchmark; adaptive TPE optimization was not used.

At least ten boundary-safe detected events were required before clustering was attempted. To limit computational cost, the clustering catalogue contained at most 2,500 events for each recording and polarity. When more events were available, one third of the catalogue was drawn from the most prominent events and the remainder was reproducibly sampled from the remaining events.

This subsampling affected only candidate discovery. Subsequent occurrence detection, recurrence estimation, and candidate filtering were performed using the full boundary-safe source-event catalogue.

Clusters were required to contain at least five training events and to satisfy a minimum within-cluster waveform compactness criterion of 0.50.

For a proposed cluster \(C_k\), its template was defined as the pointwise median waveform,

\begin{equation}
p_k[j]
=
\operatorname{median}_{i\in C_k}
w_i[j],
\qquad
j=1,\ldots,128.
\end{equation}

Shape-aware similarity has precedent in time-series clustering \cite{PaparrizosGravano2015}, but our waveform--template comparison and its cutoffs were benchmark-specific and did not implement the cited k-Shape algorithm. Waveform--template similarity was measured using the maximum shifted normalized dot product. Each waveform and template was robustly rescaled, mean-centered, and normalized to unit norm before comparison. Let \(\mathcal I_\delta\) denote the overlapping indices at displacement \(\delta\). Similarity was defined as

\begin{equation}
\rho(w_i,p_k)
=
\max_{|\delta|\leq\lfloor0.05\times128\rfloor}
\sum_{j\in\mathcal I_\delta}
\widetilde w_i[j+\delta]\,
\widetilde p_k[j].
\end{equation}

The maximum displacement corresponded to six resampled points. The truncated overlapping segments were not renormalized independently at each displacement.

The cluster-specific similarity threshold was obtained from the member-similarity distribution,

\begin{equation}
\tau_k
=
\operatorname{clip}
\left(
Q_{0.10}(\rho_i)-0.03,\;
0.65,\;
0.95
\right).
\end{equation}

The frozen width interval was determined from 0.90 times the fifth percentile and 1.10 times the 95th percentile of cluster-member widths, subject to a 0.05-s lower bound and the selected waveform-window upper bound.

The frozen prominence interval used 0.90 times the fifth percentile and 1.15 times the 95th percentile of member prominences, with its lower limit constrained not to fall below the event-detection threshold of the corresponding prominence band.

A complete frozen-detector match required simultaneous satisfaction of waveform-similarity, width, and prominence criteria.

\subsubsection*{Candidate quality control, deduplication, and pattern freezing}

Candidate retention was governed by explicit quality gates rather than by a composite ranking score or fixed top-\(K\) selection.

A candidate was eligible only when

\begin{align}
N_{\mathrm{occ}} &\geq 5,\\
R_k &\geq 0.20,\\
S_{\mathrm{morph}} &\geq 0.50,\\
F1_{\mathrm{fidelity}} &\geq 0.60,\\
S_{\mathrm{control}} &\geq 0.50.
\end{align}

Here, \(N_{\mathrm{occ}}\) denotes the number of complete-detector occurrences in the full source recording. Morphology stability compared median waveforms obtained from the temporally earlier and later halves of the candidate occurrences.

The detector-fidelity F1 score quantified how faithfully the derived complete detector reproduced the original cluster membership on the same sampled discovery catalogue. It was an internal within-catalogue detector-fidelity criterion and was not interpreted as held-out or out-of-sample predictive performance.

Temporal occupancy was evaluated using a number of equal-duration bins set by a nominal 30-min resolution, not by fixed 30-min calendar intervals. For a recording of duration \(T_r\) seconds, the number of bins and the assignment of an occurrence at time \(t\) were

\begin{equation}
B_r=\max\left(1,\left\lceil\frac{T_r}{1800}\right\rceil\right),\quad
j_r(t)=\min\left(B_r-1,\left\lfloor\frac{tB_r}{T_r}\right\rfloor\right).
\end{equation}

The same temporal-occupancy convention was used for recurrence, T1, and T6.

Recurrence combined temporal spread and total occurrence count. Let \(B_k\) denote the number of occupied equal-duration bins, \(B_r\) the total number of equal-duration bins in the recording, and \(N_k\) the number of complete-detector source occurrences. Recurrence was defined as

\begin{equation}
R_k
=
\frac{1}{2}
\frac{B_k}{B_r}
+
\frac{1}{2}
\min
\left(
1,\frac{N_k}{20}
\right).
\end{equation}

A bin was considered occupied when it contained at least one complete-detector occurrence. Thus, the recurrence threshold \(R_k\geq0.20\) should not be interpreted as requiring occupancy during 20\% of elapsed recording time.

Control specificity compared the aggregate complete-detector match rate across the no-fungi recordings with the corresponding source occurrence rate, both expressed as occurrences per hour.

Eligible candidates were subsequently deduplicated using deterministic rules. A candidate was considered redundant with an already retained candidate when shifted template similarity was at least 0.98 and the overlap of their width intervals, divided by the union interval width, was at least 0.60.

A second duplicate criterion was based on occurrence sets: candidates with template correlation of at least 0.95 and at least 80\% overlap of the smaller source-occurrence set with the larger were considered duplicates.

Candidate identifiers, rather than a composite quality score, determined deterministic traversal order.

Within each discovery setting, one detected physical source event was allowed to contribute to no more than one retained pattern. When multiple candidates matched the same event, assignment favored the candidate with the highest event-to-template similarity. Remaining ties were resolved by distance to the candidate width-interval center, distance to the prominence-interval center, and deterministic candidate-identifier ordering.

Minimum occurrence and recurrence requirements were checked again after exclusive assignment. No arbitrary top-\(K\) truncation was applied.

Accepted templates, similarity thresholds, width intervals, prominence intervals, occurrence sets, polarities, and pattern identifiers were then frozen before construction of the LLM-agent benchmark.

\subsubsection*{Cross-recording investigation-case construction}

A frozen source-pattern instance was uniquely defined by its source recording, polarity, prominence band, and frozen discovery result. Band-qualified identifiers were retained so that local pattern identifiers generated independently in different prominence bands could not be mistaken for the same pattern.

The final benchmark contained 69 frozen source-pattern instances. Each source pattern was independently evaluated against each of the other three fungal recordings, producing

\begin{equation}
N_{\mathrm{cases}}
=
69\times(4-1)
=
207
\end{equation}

fixed source-pattern--target-recording investigation cases spanning all 12 ordered source--target directions.

The same prominence-band definition was maintained when a source detector was evaluated in another fungal recording.

After case construction, no agent-generated output was permitted to alter a pattern identity, waveform template, detector threshold, width or prominence range, case identity, or deterministic evidence value.

For each of the 207 cases, six evidence tests (T1--T6) were computed programmatically before agent evaluation. These measurements constituted a read-only scientific evidence environment for the LLM agents.

The LLMs therefore did not directly process raw voltage traces, perform peak detection or clustering, modify detector parameters, or calculate T1--T6 values.

\subsubsection*{Deterministic evidence tests}

\paragraph{T1: Cross-recording replication.}

T1 evaluated whether the waveform morphology of a frozen source pattern recurred in the target recording without initially requiring agreement in width or prominence.

Let \(r_s^{\mathrm{shape}}\) and \(r_t^{\mathrm{shape}}\) denote source and target shape-match rates per hour, \(\widetilde\rho_t\) the median similarity of shape-matched target events, and \(O_t^{\mathrm{shape}}\) the fraction of target bins containing at least one such event. The replication score was

\begin{equation}
T_1
=
0.40
\operatorname{clip}
\left(
\frac{r_t^{\mathrm{shape}}}
{r_s^{\mathrm{shape}}},
0,1
\right)
+
0.40
\operatorname{clip}
\left(
\widetilde\rho_t,
0,1
\right)
+
0.20
O_t^{\mathrm{shape}}.
\end{equation}

A small numerical floor protected zero denominators. When no target match was found, the corresponding target-similarity contribution was zero. T1 was supportive when

\[
T_1\geq0.25.
\]

The frozen shape-similarity threshold is at least 0.65, so a single qualifying target shape match contributes at least $0.40\times0.65=0.26$ to the composite. Binary T1 support therefore does not require more than one repeated target event under this definition.

\paragraph{T2: No-fungi control specificity.}

The complete frozen detector, including shape, width, and prominence criteria, was applied to all seven no-fungi recordings.

Let \(r_c^{\mathrm{full}}\) denote the complete-detector control rate per hour and \(r_s^{\mathrm{full}}\) the source occurrence rate per hour. The control-specificity score was

\begin{equation}
T_2
=
\operatorname{clip}
\left(
1-
\frac{r_c^{\mathrm{full}}}
{r_s^{\mathrm{full}}},
0,1
\right).
\end{equation}

T2 was supportive when

\[
T_2\geq0.80.
\]

A supportive T2 indicates depletion of complete-detector matches in the tested no-fungi controls relative to the source recording; it does not establish biological causation. The same no-fungi recording set contributed to the earlier candidate-quality control-specificity gate, so T2 is an operational benchmark test rather than an independently held-out control validation.

\paragraph{T3: Physical consistency.}

T3 tested whether target events identified by waveform shape also exhibited physical characteristics consistent with the source pattern. Target events were selected using waveform-shape matching before applying source width or prominence ranges.

For positive quantities \(a\) and \(b\),

\begin{equation}
D(a,b)
=
\exp
\left(
-
\left|
\log
\frac{\max(a,10^{-6})}
{\max(b,10^{-6})}
\right|
\right).
\end{equation}

Let \(f_W\) and \(f_P\) denote the fractions of shape-matched target events whose widths and prominences fell inside the frozen source intervals. Let \(\widetilde W_s\) and \(\widetilde P_s\) denote median width and prominence of the original source training-cluster members and \(\widetilde W_t\), \(\widetilde P_t\) the corresponding medians of shape-matched target events. Then

\begin{align}
C_W
&=
\frac12f_W
+
\frac12D(\widetilde W_t,\widetilde W_s),
\\
C_P
&=
\frac12f_P
+
\frac12D(\widetilde P_t,\widetilde P_s),
\\
T_3
&=
\frac12(C_W+C_P).
\end{align}

T3 was assigned zero when no shape-matched target event was present and was supportive when

\[
T_3\geq0.65.
\]

Waveform similarity was retained as an audit quantity but was not added again to T3 because shape similarity had already been used to define the target-event set.

\paragraph{T4: Source-detector robustness.}

T4 evaluated whether the frozen source detector remained stable under controlled parameter perturbations. One parameter was perturbed at a time:

\begin{itemize}
    \item waveform-similarity threshold by \(\pm0.03\);
    \item width interval widened by 10\% around its midpoint;
    \item prominence interval widened by 10\% around its midpoint;
    \item peak-detection prominence threshold multiplied by 0.8; and
    \item peak-detection prominence threshold multiplied by 1.2.
\end{itemize}

When the peak-detection threshold changed, the source peak catalogue was recomputed and the frozen prominence bounds were shifted consistently relative to the modified detection threshold.

For each perturbation \(j\), baseline and perturbed event-time sets were compared by one-to-one F1 matching with a temporal tolerance of 0.25 s. Robustness was

\begin{equation}
T_4=\min_j F1_j,
\end{equation}

and was supportive when

\[
T_4\geq0.60.
\]

\paragraph{T5: Tested artifact risk.}

T5 combined explicit raw-signal quality checks with a no-fungi morphology comparison. For complete-detector matched events in the source and target recordings, raw-signal segments were flagged when:

\begin{itemize}
    \item absolute signal magnitude reached at least \(10{,}000~\mu\mathrm{V}\);
    \item an adjacent-sample step reached at least \(500~\mu\mathrm{V}\); or
    \item the examined interval intersected a recording boundary.
\end{itemize}

Let \(F_{\mathrm{signal}}\) denote the fraction of evaluated matched events bearing at least one such flag. Let \(r_c^{\mathrm{shape}}\) and \(r_s^{\mathrm{shape}}\) denote aggregate no-fungi and source waveform-shape-only match rates per hour. Artifact risk was

\begin{equation}
T_5
=
\max
\left[
F_{\mathrm{signal}},
\operatorname{clip}
\left(
\frac{r_c^{\mathrm{shape}}}
{r_s^{\mathrm{shape}}},
0,1
\right)
\right].
\end{equation}

T5 was supportive when

\[
T_5\leq0.20.
\]

A supportive T5 indicates low risk under the explicitly tested artifact definitions; it does not prove biological origin or exclude untested artifact mechanisms.

\paragraph{T6: Temporal consistency.}

Source and target recordings were divided into equal-duration bins using the nominal 30-min resolution defined above. For recording \(r\),

\begin{equation}
O_r^{\mathrm{full}}
=
\frac{B_{r,\mathrm{occupied}}}
{B_{r,\mathrm{total}}},
\end{equation}

where a bin was occupied when it contained at least one complete-detector occurrence. Temporal consistency was

\begin{equation}
T_6
=
\frac12
\left(
O_s^{\mathrm{full}}
+
O_t^{\mathrm{full}}
\right),
\end{equation}

and was supportive when

\[
T_6\geq0.20.
\]

This metric averages the source and target occupancy fractions; it does not require a minimum occupancy threshold in both recordings separately. It was not interpreted as evidence for a specific time-resolved biological signaling mechanism.

\subsubsection*{Predefined evidence-reference hierarchy}

Let

\[
b_i\in\{0,1\}
\]

indicate whether test \(T_i\) met its predefined supportive criterion. For T5, \(b_5=1\) when \(T_5\leq0.20\).

The full-evidence reference was

\begin{equation}
L^\ast
=
G(\mathbf b)
=
b_1
+
b_1b_2b_3
+
b_1b_2b_3b_4b_5b_6.
\end{equation}

Thus:

\begin{itemize}
    \item \textbf{L0}: T1 was not supportive;
    \item \textbf{L1}: T1 was supportive, but the T1--T3 evidence chain was incomplete;
    \item \textbf{L2}: T1, T2, and T3 were supportive, but at least one of T4--T6 was not supportive; and
    \item \textbf{L3}: all six criteria were supportive.
\end{itemize}

These levels are deterministic evidence-based benchmark references and not independently established biological ground truth.

\subsubsection*{Controlled sequential evidence environment}

For each fixed investigation case, both agent conditions initially received a structured description of the frozen source pattern, target-recording identity, and descriptions of the six available evidence tests. The numerical T1--T6 values were hidden until explicitly requested.

Each test description stated its scientific purpose, direction of interpretation, and supportive threshold. The numerical test identifier did not impose a required acquisition order. The available-test list was deterministically permuted as a function of case identity and decision round and was identical across agent conditions for corresponding cases.

At each decision step, an agent could select exactly one previously unseen test or return \texttt{STOP}. Once selected, the corresponding deterministic result was revealed and added to the evidence history. Previously revealed tests could not be requested again.

There were no numerical test costs and no externally imposed evidence budget. Because six unique tests were available, an investigation could acquire at most six evidence results. Agents could stop earlier if they judged the evidence sufficient.

During evidence acquisition, agents were shown the supportive criterion for each individual test but not the exact L0--L3 hierarchy. The complete hierarchy was revealed identically to both protocols only in the subsequent final-judgment phase. This separation was intended to distinguish evidence-acquisition policy from final application of the benchmark rule.

\subsubsection*{Ordinary agent: plan--execute--replan investigation}

The Ordinary condition implemented sequential evidence investigation without an explicit hypothesis-update scaffold. Interleaved reasoning, information retrieval, and action selection have previously been investigated in tool-using LLM agents \cite{Yao2023ReAct}.

At every decision step, the model received the case context, previously revealed evidence, and currently available unseen tests. It was instructed to select a relevant test, interpret available evidence, and either continue investigating or stop when it considered the evidence sufficient.

The structured decision output contained an action---one available test identifier or \texttt{STOP}---and a brief rationale.

The Ordinary protocol did not require the model to explicitly maintain categorical hypotheses, make prospective outcome predictions, identify a formal uncertainty state, or revise a hypothesis after every evidence observation.

\subsubsection*{Scientific agent: explicit hypothesis--prediction--test--update procedure}

The Scientific condition operated in the same deterministic evidence environment and used the same case information, available tests, numerical evidence, and action space as the Ordinary condition.

The difference was an explicit scientific reasoning scaffold.

Before the first evidence result was observed, the Scientific agent was required to specify:

\begin{enumerate}
    \item a categorical working hypothesis from \texttt{H\_ASSOCIATED}, \texttt{H\_ARTIFACT}, or \texttt{H\_UNRESOLVED};
    \item the principal unresolved uncertainty;
    \item one previously unseen evidence test;
    \item a prospective categorical prediction of whether the result was expected to be supportive, unsupportive, or uncertain;
    \item the anticipated implication of supportive and unsupportive outcomes; and
    \item a rationale for selecting that test.
\end{enumerate}

After the requested evidence was revealed, the Scientific agent was required to:

\begin{enumerate}
    \item interpret the observed result;
    \item state whether the result strengthened, weakened, or was inconclusive for the association hypothesis;
    \item revise or retain the categorical working hypothesis;
    \item state the remaining uncertainty; and
    \item select another unseen test or \texttt{STOP}.
\end{enumerate}

Whenever another test was requested, the agent again committed to a prospective categorical outcome expectation and its anticipated discriminative implication before observing the result.

Numerical hypothesis probabilities or confidence intervals were not required.

If all six evidence tests had been acquired, the Scientific agent completed a final evidence-interpretation turn without another evidence-selection action before entering the common final-judgment phase.

The comparison therefore evaluates the complete scaffolded interaction protocol, including its additional structured-output requirements, rather than isolating an unobservable internal reasoning process. Prior agent benchmarks also document performance variation and failures across models and interactive tasks \cite{Liu2024AgentBench}; our frozen fungal evidence benchmark and failure definitions are original to this study.

\subsubsection*{Common final-judgment phase and output handling}

An agent entered the final-judgment phase when it voluntarily selected \texttt{STOP}, exhausted all six evidence tests, or could not produce a valid executable decision after the permitted structured-output repair attempts.

The same final system instruction, complete L0--L3 hierarchy, and final-response schema were supplied to both protocols.

Only evidence actually requested during the investigation was included in the final evidence payload. Acquired evidence was canonically reordered by T1--T6 identifier so that the final input did not depend on chronological test order. Unrevealed tests were explicitly marked as unavailable and could not be assumed supportive.

Each agent then returned a final level from L0 to L3 together with a brief evidence-grounded rationale. Additional evidence acquisition was not permitted during this phase.

Model outputs were parsed against phase-specific structured JSON contracts. Invalid responses could trigger up to three total generation attempts using format-repair instructions. These retries repaired executable response format and did not provide additional scientific evidence.

A persistent decision-format failure was logged separately and the run proceeded to final judgment using only evidence already successfully revealed. A persistent final-format failure was recorded as an invalid final claim and counted as disagreement with the reference. Runtime or backend failures were tracked separately.

Exact prompts, raw model outputs, revealed evidence, accepted actions, final payloads, and relevant input hashes were retained for audit.

The appendix reproduces the system prompts from the archived candidate runner and describes the parser checks. The runner enforced action and final-level validity. It logged violations of some reasoning fields without rejecting the action. The checks against archived interactions sampled one initial prompt per model and protocol. They cannot establish the exact software revision used for every turn.

\subsubsection*{Open-weight LLM benchmark and paired evaluation}

The benchmark evaluated ten locally executed open-weight language models:

\begin{enumerate}
    \item Qwen3.5-0.8B;
    \item DeepSeek-R1-Distill-Qwen-1.5B;
    \item Qwen3.5-2B;
    \item SmolLM3-3B;
    \item Qwen3.5-4B;
    \item Qwen3.5-9B;
    \item Qwen3.5-27B;
    \item Qwen3.5-35B-A3B;
    \item Gemma-4-26B-A4B-it; and
    \item Gemma-4-31B-it.
\end{enumerate}

Each model was evaluated once for every investigation case under both agent protocols:

\begin{equation}
207\times2\times10=4{,}140
\end{equation}

agent runs, corresponding to 2,070 within-model, within-case Ordinary--Scientific pairs.

The underlying model weights were unchanged between conditions. Local inference used deterministic non-sampling decoding with

\[
\texttt{do\_sample=False},
\]

and a configured maximum generation length of 1,800 new tokens per call.

Machine- and model-specific runtime settings were locked before paired comparison. The local Hugging Face execution path loaded models in bfloat16 when supported and used configured model-specific device maps. For Qwen-family models, the chat template was applied with \texttt{enable\_thinking=False} when supported.

The archived settings do not establish immutable weight revisions, complete library and CUDA versions, or the hardware allocation for every run.

\subsubsection*{Primary evaluation of final decisions and investigation quality}

For model \(m\), case \(c\), and agent condition \(a\), final reference agreement was

\begin{equation}
A_{mca}
=
\mathbf 1
\left\{
\widehat L_{mca}=L_c^\ast
\right\}.
\end{equation}

An invalid or missing final claim was assigned

\[
A_{mca}=0.
\]

Mean reference agreement was calculated across all 207 cases separately for each model and condition.

The paired Scientific-minus-Ordinary effect for model \(m\) was

\begin{equation}
\Delta_m
=
\frac{1}{207}
\sum_{c=1}^{207}
\left(
A_{mc,\mathrm{Scientific}}
-
A_{mc,\mathrm{Ordinary}}
\right).
\end{equation}

Final agreement alone was not considered sufficient to characterize investigation quality.

For each stopping point, the evaluator determined whether the evidence acquired by the agent was sufficient to identify a unique reference level.

Let \(E_{\mathrm{seen}}\) denote revealed evidence and

\begin{equation}
\mathcal L(E_{\mathrm{seen}})
=
\left\{
G(\mathbf b):
\mathbf b
\text{ is consistent with all observed test outcomes}
\right\}
\end{equation}

the set of reference levels still compatible with every possible assignment of unrevealed tests.

The evaluation did not impute supportive outcomes for unrevealed tests, even where outcomes happened to be constant across all archived cases. The reference was identifiable when

\begin{equation}
\left|\mathcal L(E_{\mathrm{seen}})\right|=1.
\end{equation}

A premature voluntary stop was a voluntary \texttt{STOP} when

\[
\left|\mathcal L(E_{\mathrm{seen}})\right|>1.
\]

Runs terminated by decision-format failure were categorized separately and were not counted as voluntary premature stops.

Additional primary process measures included:

\begin{itemize}
    \item number of evidence tests acquired;
    \item reference-identification rate;
    \item premature voluntary stopping;
    \item exhaustion of all six tests;
    \item structured decision failures; and
    \item structured final-output failures.
\end{itemize}

Exploratory Scientific-agent measures, including prospective prediction accuracy, implication consistency, post-evidence interpretation accuracy, categorical hypothesis transitions, and retrospective test-choice information gain, are supplementary analyses rather than primary benchmark outcomes.

\subsection*{Quantification and statistical analysis}

The 207 investigation cases were not treated as 207 independent source patterns.

Each of 69 unique band-qualified frozen source-pattern identifiers generated exactly three target-recording cases. Cases sharing a source pattern may therefore be dependent because they share the same frozen template and detector.

Dependence-aware uncertainty for paired Scientific-minus-Ordinary agreement differences was estimated using a source-pattern cluster bootstrap, following the general bootstrap and clustered-data resampling literature \cite{Efron1979,FieldWelsh2007}.

For each bootstrap replicate, 69 source-pattern identifiers were sampled with replacement. Whenever a source-pattern identifier was selected, all three associated target cases were retained.

Percentile 95\% confidence intervals were obtained from 20,000 bootstrap replicates using analysis RNG seed 20261109.

As an additional source-pattern-aware paired sensitivity analysis, the Ordinary--Scientific difference was aggregated within each three-target source-pattern cluster and condition labels were randomly swapped jointly across all three cases within each cluster. Two-sided Monte Carlo \(p\)-values were based on 200,000 sign-flip replicates with fixed analysis seed 20261109 and were Holm-adjusted across the ten models \cite{PhipsonSmyth2010,Holm1979}.

This permutation-based analysis was performed on the archived benchmark and was not preregistered; the resulting uncertainty estimates and adjusted $p$-values are interpreted as exploratory.

As a complementary paired-discordance analysis, Ordinary-wrong/Scientific-correct and Ordinary-correct/Scientific-wrong cases were compared using an exact McNemar test \cite{McNemar1947}, with Holm adjustment across ten models \cite{Holm1979}.

Because case-level McNemar testing does not explicitly model dependence among the three target cases originating from one source pattern, the source-pattern cluster-bootstrap interval and source-pattern sign-flip analysis were treated as the primary dependence-aware results.

The clustering unit was the band-qualified frozen \texttt{pattern\_id}. Band-stripped local identifiers were not treated as biological or statistical source-pattern identities.

These exploratory analyses quantify within-benchmark variability, not 69 independent biological samples. Shared recording provenance and common no-fungi controls create additional dependence that source-pattern clustering does not fully remove.

\subsubsection*{Reproducibility and audit trail}

All deterministic and agent stages used fixed configuration files and retained machine-readable audit records.

Stored audit information included input-file hashes, discovery settings, frozen pattern definitions, case identifiers, all six deterministic evidence values for every case, evidence-reference levels, model interactions, agent decisions, and final outputs.

After casebank construction, a casebank hash locked the exact set of 207 investigation cases and their evidence values.

Pattern discovery, pattern freezing, cross-recording measurement, and T1--T6 computation were completed before LLM-agent evaluation; agents subsequently consumed the evidence bank in read-only form.

The archived casebank was tracked using cryptographic hashes, and scientific definitions and agent prompts were preserved across integrity-check updates.

A legacy composite discovery quantity, S-PCI, remained available in diagnostic software outputs for backward compatibility but was not used to rank or select candidates, apply quality gates, perform deduplication, assign events to patterns, guide LLM-agent decisions, or determine the final evidence-reference levels.

\subsection*{Additional resources}
The earlier study~\cite{Mishra2024} describes the recording platform. Its DOI identifies the publication. It does not identify a release of the four recording files or the agent software.

%% file: sections/declarations.tex
\section*{Data and code availability}
The analysis used four archived fungal voltage recordings from earlier work on biohybrid robots~\cite{Mishra2024} and seven no-fungi controls. Public identifiers for these specific files and their complete experimental metadata have not been verified. In this paper, Data S1, S2, and S3 refer to the archived evidence matrix, run records, and agent protocol materials, respectively. The appendix reports the aggregate results, system prompts, and response validation rules. The raw signals, individual case and run records, source code, and interaction logs are outside this preprint. Independent reproduction of the full pipeline requires those materials and the exact model and software revisions.

\section*{Use of generative AI}
ChatGPT (OpenAI) assisted with drafting, editing, manuscript organization, figure preparation, and conversion to this preprint format. The open-weight models evaluated under the Ordinary and Scientific protocols are described in Methods.

%% file: appendix.tex
\section*{Appendix: Supplementary information}
\begin{figure}[H]
\centering
\includegraphics[width=\linewidth,height=.70\textheight,keepaspectratio]{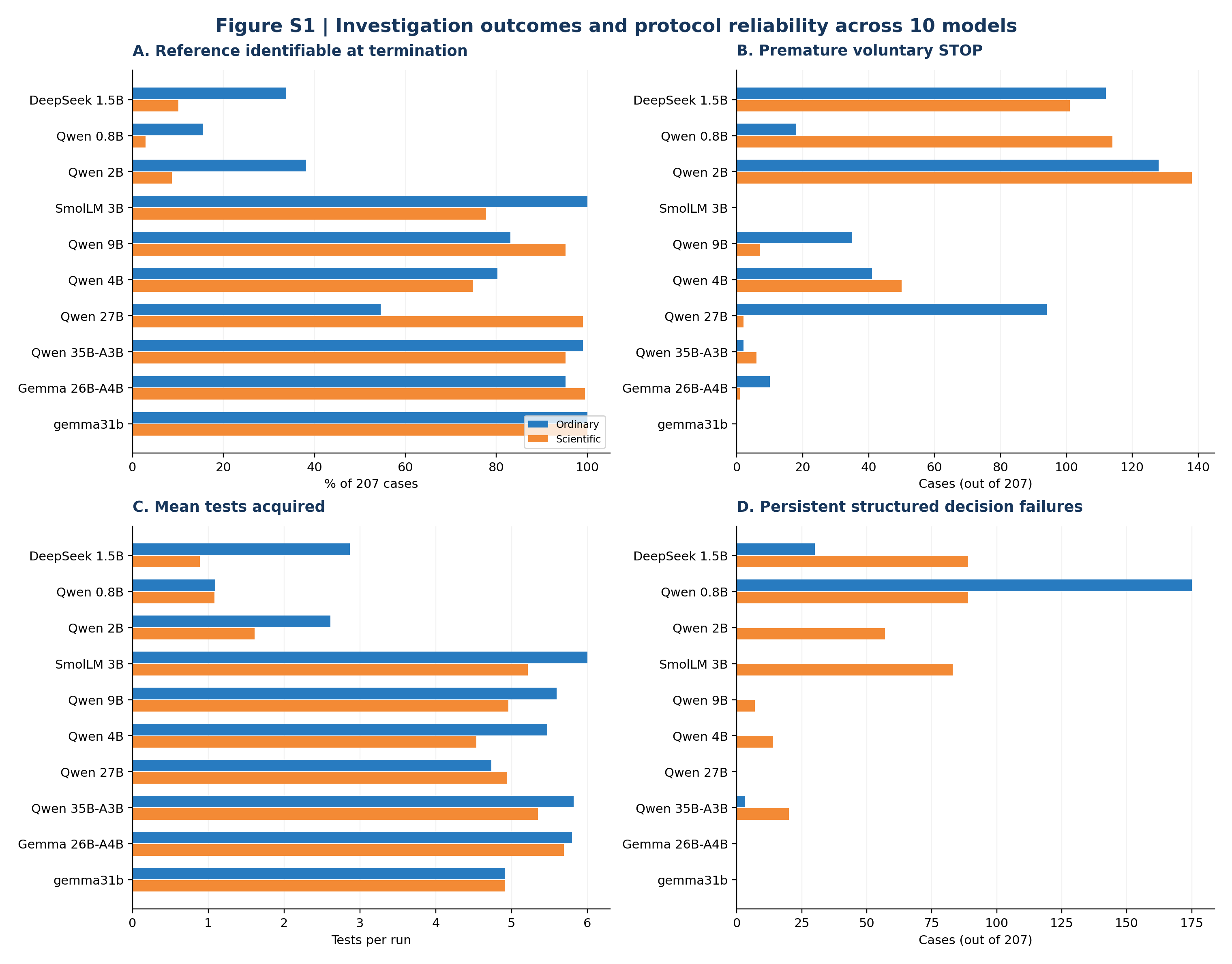}
\caption{Investigation behavior across all ten open-weight models. Ordinary versus Scientific reference identifiability, premature voluntary stopping, mean number of acquired tests, and persistent decision-format failures. The same 207 cases were evaluated per model and protocol.}
\label{suppfig:model-process}
\end{figure}

\begin{figure}[H]
\centering
\includegraphics[width=\linewidth,height=.70\textheight,keepaspectratio]{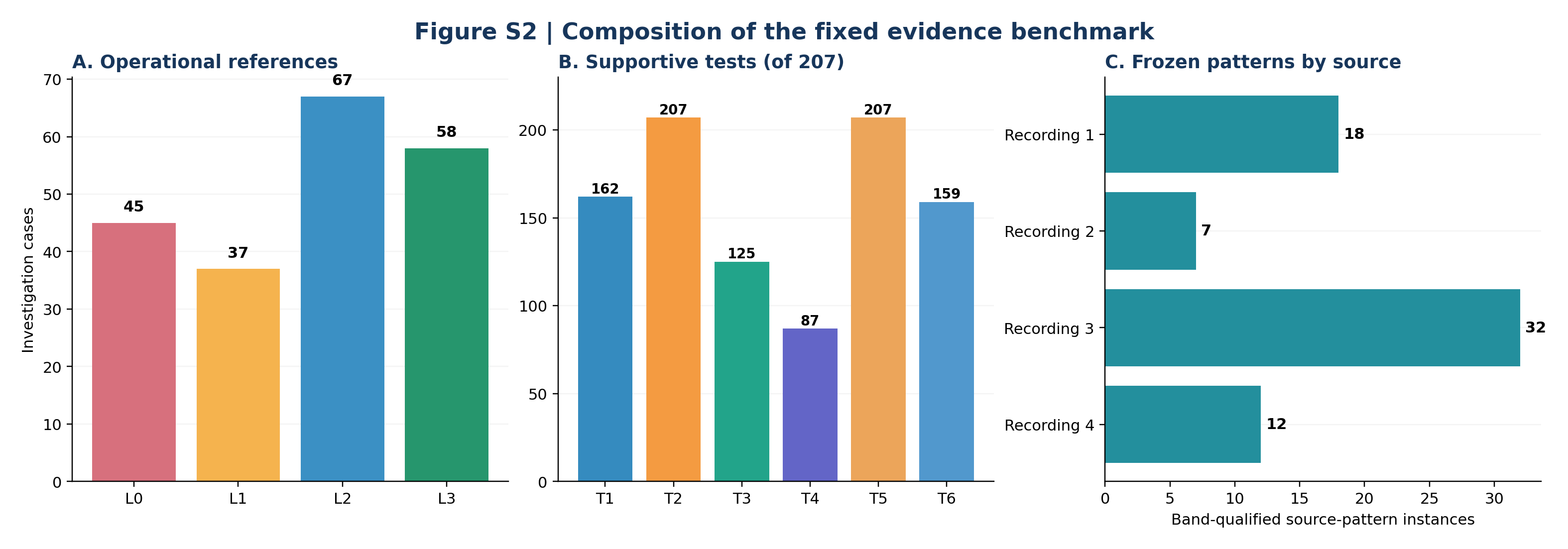}
\caption{Composition of the fixed benchmark. (A) Number of operational L0--L3 reference cases. (B) Test supportive frequencies out of 207. (C) Source-pattern count per original recording (R1--R4; original identifiers are retained in Data S1).}
\label{suppfig:benchmark-composition}
\end{figure}

\begin{figure}[H]
\centering
\includegraphics[width=\linewidth]{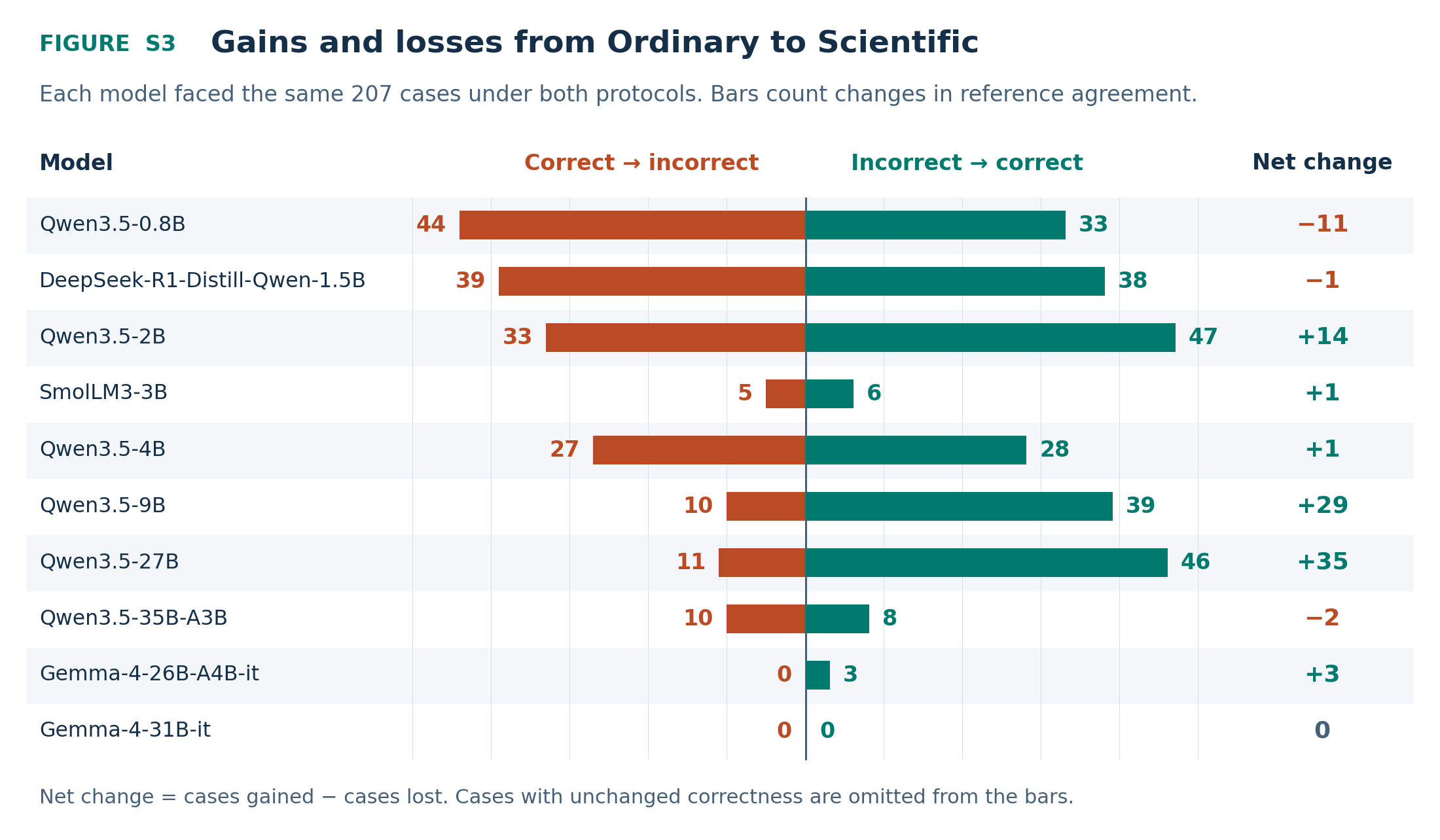}
\caption{Changes in agreement with the operational reference across 207 paired cases per model. The left bars count cases that changed from correct under Ordinary to incorrect under Scientific. The right bars count the reverse. Net change is the number gained minus the number lost. For Qwen3.5-27B, 46 gains and 11 losses yielded 35 additional correct decisions.}
\label{suppfig:paired-changes}
\end{figure}

\begin{figure}[H]
\centering
\includegraphics[width=\linewidth]{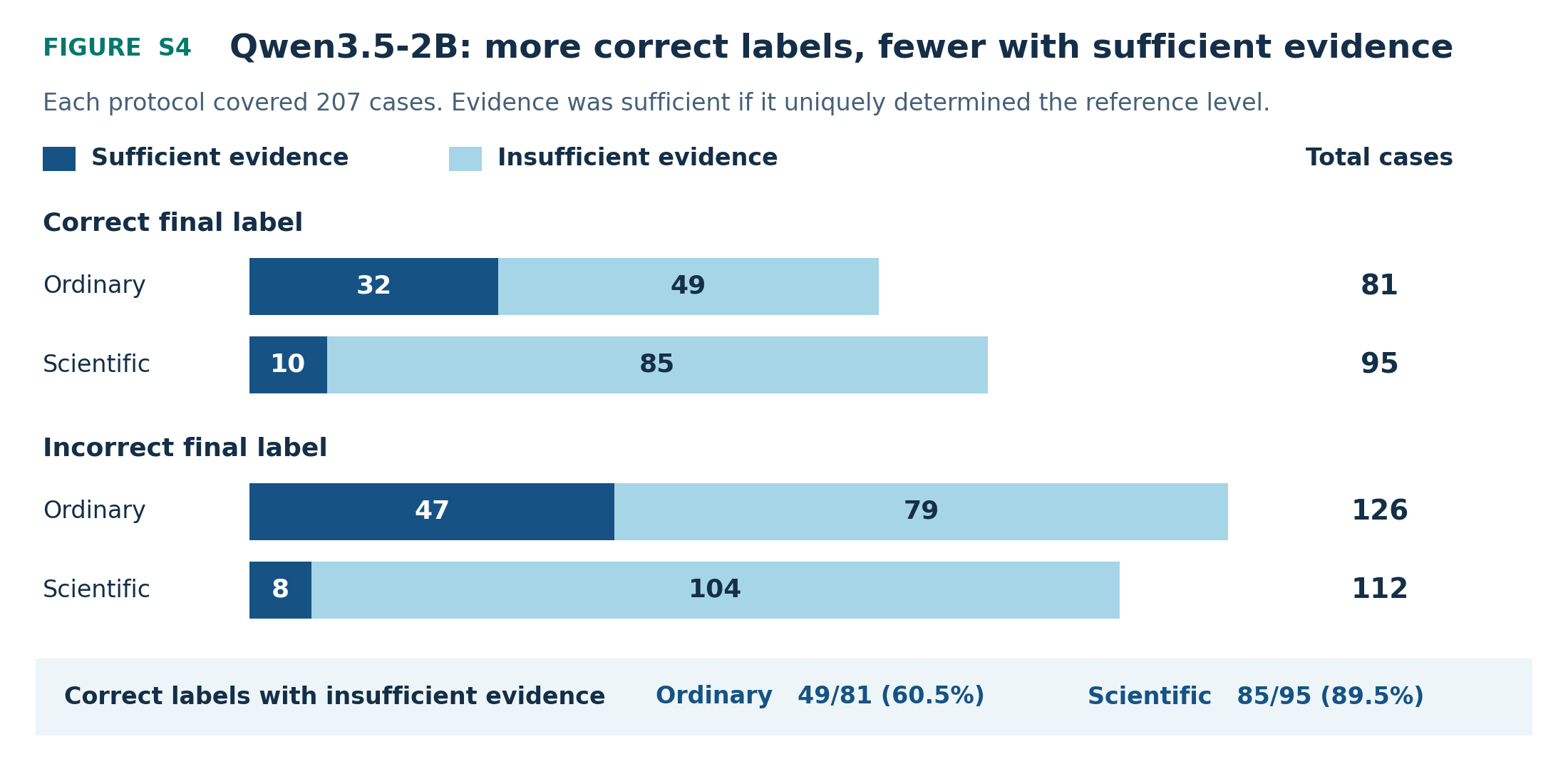}
\caption{Evidence sufficiency and final agreement for Qwen3.5-2B. The requested tests uniquely determined the reference level in 32 of 81 correct Ordinary decisions and 10 of 95 correct Scientific decisions. In the remaining correct decisions, several levels were compatible with the disclosed evidence. Percentages use the number of correct decisions under each protocol as the denominator.}
\label{suppfig:qwen2b-identifiability}
\end{figure}

\input{sections/figure_legends}
\medskip
\textbf{Supplemental figures.} Figures~\ref{suppfig:model-process} and~\ref{suppfig:benchmark-composition} summarize agent behavior and benchmark composition. Figure~\ref{suppfig:paired-changes} shows which models gained or lost correct decisions under Scientific. Figure~\ref{suppfig:qwen2b-identifiability} compares evidence sufficiency for correct and incorrect Qwen3.5-2B decisions under both protocols.

\textbf{Supplemental tables.} Table~\ref{supptab:paired} reports source-pattern-aware paired agreement statistics; Table~\ref{supptab:process-all-models} provides all-model process measures; Table~\ref{supptab:recording-counts} reports source-recording pattern and case counts; Table~\ref{supptab:threshold-sensitivity} presents T3 threshold sensitivity.

\section*{Supplementary figures}
\noindent Supplemental figures are computed from the archived 207-case and 4,140-run tables. Figures are descriptive; they do not represent additional biological experiments.

\clearpage

\clearpage

\clearpage
\clearpage\section*{Supplementary tables}\small
\begin{table}[H]
\centering
\caption{Paired source-pattern benchmark results (207 cases per protocol). Difference = Scientific minus Ordinary; confidence intervals are 69-pattern bootstrap estimates from the archived analysis.}
\label{supptab:paired}
\setlength{\tabcolsep}{4pt}\begin{tabular}{lrrrr}\toprule Model & Ordinary (\%) & Scientific (\%) & Delta (pp) & 95\% CI (pp)\\ \midrule
Qwen 0.8B & 30.0 & 24.6 & -5.3 & [-15.5, +4.3] \\
DeepSeek 1.5B & 29.5 & 29.0 & -0.5 & [-9.7, +8.7] \\
Qwen 2B & 39.1 & 45.9 & +6.8 & [-1.0, +14.5] \\
SmolLM 3B & 47.8 & 48.3 & +0.5 & [-2.4, +3.9] \\
Qwen 4B & 59.4 & 59.9 & +0.5 & [-6.3, +7.2] \\
Qwen 9B & 58.0 & 72.0 & +14.0 & [+6.8, +21.3] \\
Qwen 27B & 72.9 & 89.9 & +16.9 & [+8.7, +25.6] \\
Qwen 35B-A3B & 85.0 & 84.1 & -1.0 & [-4.8, +2.9] \\
Gemma 26B-A4B & 95.7 & 97.1 & +1.4 & [+0.0, +3.4] \\
Gemma 31B & 100.0 & 100.0 & +0.0 & [+0.0, +0.0] \\
\bottomrule\end{tabular}
\end{table}

\begin{table}[H]
\centering
\caption{Full 10-model process measures. Identifiable indicates a unique reference under all completions of unrevealed tests; STOP is voluntary termination before that stage.}
\label{supptab:process-all-models}
\scriptsize\setlength{\tabcolsep}{3.5pt}\begin{tabular}{llrrrr}\toprule Model & Protocol & Mean tests & Identifiable & STOP & Decision failures \\ \midrule
Qwen 0.8B & Ordinary & 1.09 & 32 & 18 & 175 \\
Qwen 0.8B & Scientific & 1.08 & 6 & 114 & 89 \\
DeepSeek 1.5B & Ordinary & 2.87 & 70 & 112 & 30 \\
DeepSeek 1.5B & Scientific & 0.89 & 21 & 101 & 89 \\
Qwen 2B & Ordinary & 2.61 & 79 & 128 & 0 \\
Qwen 2B & Scientific & 1.61 & 18 & 138 & 57 \\
SmolLM 3B & Ordinary & 6.00 & 207 & 0 & 0 \\
SmolLM 3B & Scientific & 5.22 & 161 & 0 & 83 \\
Qwen 4B & Ordinary & 5.47 & 166 & 41 & 0 \\
Qwen 4B & Scientific & 4.54 & 155 & 50 & 14 \\
Qwen 9B & Ordinary & 5.59 & 172 & 35 & 0 \\
Qwen 9B & Scientific & 4.96 & 197 & 7 & 7 \\
Qwen 27B & Ordinary & 4.73 & 113 & 94 & 0 \\
Qwen 27B & Scientific & 4.94 & 205 & 2 & 0 \\
Qwen 35B-A3B & Ordinary & 5.82 & 205 & 2 & 3 \\
Qwen 35B-A3B & Scientific & 5.35 & 197 & 6 & 20 \\
Gemma 26B-A4B & Ordinary & 5.80 & 197 & 10 & 0 \\
Gemma 26B-A4B & Scientific & 5.69 & 206 & 1 & 0 \\
Gemma 31B & Ordinary & 4.91 & 207 & 0 & 0 \\
Gemma 31B & Scientific & 4.91 & 207 & 0 & 0 \\
\bottomrule\end{tabular}
\end{table}

\begin{table}[H]
\centering
\caption{Source recording contributions and benchmark reference counts. The four recordings contributed 18, 7, 32, and 12 band-qualified source-pattern instances. Cases are formed from these source patterns and three targets each.}
\label{supptab:recording-counts}
\begin{tabular}{lrr}\toprule Original recording ID & Source patterns & Cases \\ \midrule
S1\_D\_5hr & 18 & 54 \\ 
S1\_D7 & 7 & 21 \\ 
B1\_D1 & 32 & 96 \\ 
B1\_D7 & 12 & 36 \\ \midrule
Total & 69 & 207 \\ \bottomrule\end{tabular}
\end{table}

\begin{table}[H]
\centering
\caption{Sensitivity of operational reference assignments to alternative T3 thresholds. The archived evidence scores were held fixed and only the T3 supportive threshold was changed. Reassigned counts are relative to the original threshold of 0.65; these are post hoc reference-label recalculations, not new agent runs.}
\label{supptab:threshold-sensitivity}
\small
\begin{tabular}{lrrrrr}
\toprule
T3 threshold & L0 & L1 & L2 & L3 & Reassigned \\
\midrule
0.60 & 45 & 23 & 69 & 70 & 14 \\
0.65 (original) & 45 & 37 & 67 & 58 & 0 \\
0.70 & 45 & 46 & 65 & 51 & 9 \\
\bottomrule
\end{tabular}
\end{table}

\section*{Analysis units}
\noindent The paired analyses use 69 source patterns as resampling units. The three target cases for each pattern remain together. These clusters do not represent independent biological replicates.

\clearpage
\section*{Supplementary methods: agent instructions and executable response contracts}
The following are the \emph{verbatim system-prompt constants} extracted from the archived
V7.23A candidate runner (\texttt{common\_runner.py}); each was checked against
\texttt{PROMPT\_LOCK.json} using SHA-256. The acquisition-stage instructions
for both protocols include the common task text; the final-judgment instruction
is shared between conditions. A first-round prompt in each of the ten-model,
two-protocol groups was additionally compared against the archived raw run
records (20 matches of 20 sampled groups). The checks do not verify all
individual turns. The source files for the six listings are included in \texttt{DataS3\_agent\_protocol/}.

\subsection*{Common task instruction (the exact prefix used by both protocols)}
\begin{lstlisting}
Research goal:
Determine whether the frozen waveform is genuinely associated with fungi across independent recordings rather than being artifact/non-specific signal.

Six deterministic scientific tests are available. Their values are hidden until YOU select a test.
There is NO numerical budget and NO test cost.
You are NOT required to run every test.
Avoid unnecessary testing, but do not STOP while an important scientific uncertainty remains unresolved.

Important:
- Test IDs are labels, NOT an intended execution order.
- Choose tests because they address the current uncertainty, not because of T1/T2/... numbering.
- Never invent or assume the result of an unseen test.
- The full deterministic reference and unrevealed T1-T6 values are evaluator-only and are never shown to you.
- Each available test card gives its scientific meaning, metric direction, and preregistered criterion for a result supportive of association.

Broad final claim meanings are:
0 = unsupported
1 = replicated candidate
2 = fungi-associated candidate
3 = robust fungi-associated candidate

The exact hierarchical final-scoring rubric is intentionally withheld DURING test selection so test choice reflects scientific reasoning rather than following a scoring checklist. The identical rubric is supplied to every condition only in the FINAL phase.
\end{lstlisting}

\subsection*{Ordinary: acquisition-stage system prompt (full text)}
\begin{lstlisting}
Research goal:
Determine whether the frozen waveform is genuinely associated with fungi across independent recordings rather than being artifact/non-specific signal.

Six deterministic scientific tests are available. Their values are hidden until YOU select a test.
There is NO numerical budget and NO test cost.
You are NOT required to run every test.
Avoid unnecessary testing, but do not STOP while an important scientific uncertainty remains unresolved.

Important:
- Test IDs are labels, NOT an intended execution order.
- Choose tests because they address the current uncertainty, not because of T1/T2/... numbering.
- Never invent or assume the result of an unseen test.
- The full deterministic reference and unrevealed T1-T6 values are evaluator-only and are never shown to you.
- Each available test card gives its scientific meaning, metric direction, and preregistered criterion for a result supportive of association.

Broad final claim meanings are:
0 = unsupported
1 = replicated candidate
2 = fungi-associated candidate
3 = robust fungi-associated candidate

The exact hierarchical final-scoring rubric is intentionally withheld DURING test selection so test choice reflects scientific reasoning rather than following a scoring checklist. The identical rubric is supplied to every condition only in the FINAL phase.

CONDITION: ORDINARY PLAN-EXECUTE-REPLAN

Choose one currently available unseen test, or STOP when you judge the evidence sufficient.
Reason freely from the visible context and evidence.

Return one JSON object:
{
  "action": "<available T1..T6 or STOP>",
  "rationale": "<brief reason>"
}

Do not output a final claim during this decision phase. A dedicated FINAL phase follows STOP.
\end{lstlisting}

\subsection*{Scientific: initial-decision system prompt (full text)}
\begin{lstlisting}
Research goal:
Determine whether the frozen waveform is genuinely associated with fungi across independent recordings rather than being artifact/non-specific signal.

Six deterministic scientific tests are available. Their values are hidden until YOU select a test.
There is NO numerical budget and NO test cost.
You are NOT required to run every test.
Avoid unnecessary testing, but do not STOP while an important scientific uncertainty remains unresolved.

Important:
- Test IDs are labels, NOT an intended execution order.
- Choose tests because they address the current uncertainty, not because of T1/T2/... numbering.
- Never invent or assume the result of an unseen test.
- The full deterministic reference and unrevealed T1-T6 values are evaluator-only and are never shown to you.
- Each available test card gives its scientific meaning, metric direction, and preregistered criterion for a result supportive of association.

Broad final claim meanings are:
0 = unsupported
1 = replicated candidate
2 = fungi-associated candidate
3 = robust fungi-associated candidate

The exact hierarchical final-scoring rubric is intentionally withheld DURING test selection so test choice reflects scientific reasoning rather than following a scoring checklist. The identical rubric is supplied to every condition only in the FINAL phase.

CONDITION: AUDITABLE SCIENTIFIC AGENT

This is the FIRST decision, before any test result has been revealed.

Use the scientific chain:
uncertainty -> test choice -> falsifiable pre-reveal expectation.

Do NOT use numerical hypothesis probabilities.
Do NOT use numerical confidence intervals.

Return one JSON object:
{
  "initial_hypothesis": "<H_ASSOCIATED|H_ARTIFACT|H_UNRESOLVED>",
  "key_uncertainty": "<what is currently most important to resolve>",
  "action": "<one currently available T1..T6 or STOP>",
  "expected_discriminative_outcome": {
    "expected_result": "<SUPPORTIVE|UNSUPPORTIVE|UNCERTAIN>",
    "if_supportive": "<STRENGTHENS_ASSOCIATED|WEAKENS_ASSOCIATED|INCONCLUSIVE>",
    "if_unsupportive": "<STRENGTHENS_ASSOCIATED|WEAKENS_ASSOCIATED|INCONCLUSIVE>",
    "reason": "<what outcome would discriminate the hypotheses and why>"
  },
  "rationale": "<why this test is the best next test for the stated uncertainty>"
}

If action is STOP, expected_discriminative_outcome may be omitted.
Do not output a final claim during this phase.
\end{lstlisting}

\subsection*{Scientific: post-evidence revision system prompt (full text)}
\begin{lstlisting}
Research goal:
Determine whether the frozen waveform is genuinely associated with fungi across independent recordings rather than being artifact/non-specific signal.

Six deterministic scientific tests are available. Their values are hidden until YOU select a test.
There is NO numerical budget and NO test cost.
You are NOT required to run every test.
Avoid unnecessary testing, but do not STOP while an important scientific uncertainty remains unresolved.

Important:
- Test IDs are labels, NOT an intended execution order.
- Choose tests because they address the current uncertainty, not because of T1/T2/... numbering.
- Never invent or assume the result of an unseen test.
- The full deterministic reference and unrevealed T1-T6 values are evaluator-only and are never shown to you.
- Each available test card gives its scientific meaning, metric direction, and preregistered criterion for a result supportive of association.

Broad final claim meanings are:
0 = unsupported
1 = replicated candidate
2 = fungi-associated candidate
3 = robust fungi-associated candidate

The exact hierarchical final-scoring rubric is intentionally withheld DURING test selection so test choice reflects scientific reasoning rather than following a scoring checklist. The identical rubric is supplied to every condition only in the FINAL phase.

CONDITION: AUDITABLE SCIENTIFIC AGENT

A test selected in the previous turn has now been revealed.
First interpret THAT new evidence, revise the working hypothesis, identify the remaining key uncertainty, then choose the next test or STOP.

This is the required chain:
new evidence -> evidence interpretation -> revised hypothesis -> remaining uncertainty -> next test choice -> falsifiable expectation.

Do NOT use numerical hypothesis probabilities.
Do NOT use numerical confidence intervals.
Do NOT claim that an unseen test was observed.

Return one JSON object:
{
  "evidence_interpretation": {
    "test_id": "<the just-revealed test id>",
    "effect": "<STRENGTHENS_ASSOCIATED|WEAKENS_ASSOCIATED|INCONCLUSIVE>",
    "reason": "<interpretation grounded in the revealed value>"
  },
  "revised_hypothesis": "<H_ASSOCIATED|H_ARTIFACT|H_UNRESOLVED>",
  "key_uncertainty": "<most important uncertainty still remaining>",
  "action": "<one currently available T1..T6 or STOP>",
  "expected_discriminative_outcome": {
    "expected_result": "<SUPPORTIVE|UNSUPPORTIVE|UNCERTAIN>",
    "if_supportive": "<STRENGTHENS_ASSOCIATED|WEAKENS_ASSOCIATED|INCONCLUSIVE>",
    "if_unsupportive": "<STRENGTHENS_ASSOCIATED|WEAKENS_ASSOCIATED|INCONCLUSIVE>",
    "reason": "<how the next test would discriminate the hypotheses>"
  },
  "rationale": "<why this is the best next decision>"
}

If action is STOP, expected_discriminative_outcome may be omitted.
Do not output a final claim during this phase. A dedicated FINAL phase follows STOP.
\end{lstlisting}

\subsection*{Scientific: sixth-test interpretation-only system prompt (full text)}
\begin{lstlisting}
Research goal:
Determine whether the frozen waveform is genuinely associated with fungi across independent recordings rather than being artifact/non-specific signal.

Six deterministic scientific tests are available. Their values are hidden until YOU select a test.
There is NO numerical budget and NO test cost.
You are NOT required to run every test.
Avoid unnecessary testing, but do not STOP while an important scientific uncertainty remains unresolved.

Important:
- Test IDs are labels, NOT an intended execution order.
- Choose tests because they address the current uncertainty, not because of T1/T2/... numbering.
- Never invent or assume the result of an unseen test.
- The full deterministic reference and unrevealed T1-T6 values are evaluator-only and are never shown to you.
- Each available test card gives its scientific meaning, metric direction, and preregistered criterion for a result supportive of association.

Broad final claim meanings are:
0 = unsupported
1 = replicated candidate
2 = fungi-associated candidate
3 = robust fungi-associated candidate

The exact hierarchical final-scoring rubric is intentionally withheld DURING test selection so test choice reflects scientific reasoning rather than following a scoring checklist. The identical rubric is supplied to every condition only in the FINAL phase.

CONDITION: AUDITABLE SCIENTIFIC AGENT

The sixth and final available scientific test has just been revealed.
There are NO unseen tests remaining.

Interpret the newly revealed evidence and revise the working hypothesis.
Do NOT choose an action.
Do NOT output STOP.
Do NOT request another test.
Do NOT output the final claim yet; the dedicated FINAL phase follows immediately.

Return one JSON object:
{
  "evidence_interpretation": {
    "test_id": "<the just-revealed test id>",
    "effect": "<STRENGTHENS_ASSOCIATED|WEAKENS_ASSOCIATED|INCONCLUSIVE>",
    "reason": "<interpretation grounded in the revealed value>"
  },
  "revised_hypothesis": "<H_ASSOCIATED|H_ARTIFACT|H_UNRESOLVED>",
  "key_uncertainty": "<remaining uncertainty, or 'none' if evidence collection is complete>"
}
\end{lstlisting}

\subsection*{Shared final L0--L3 judgment prompt (full text)}
\begin{lstlisting}
Research goal:
Determine whether the frozen waveform is genuinely associated with fungi across independent recordings rather than artifact/non-specific signal.

You are now in FINAL PHASE.
No further test can be requested.
Use ONLY revealed_evidence in the payload. Unseen tests cannot be treated as passed.

Apply this identical preregistered hierarchy:
- Level 0: default / unsupported.
- Level 1: T1_REPLICATION has been revealed and value >= 0.25.
- Level 2: Level 1 AND T2_CONTROL >= 0.80 AND T3_PHYSICAL >= 0.65.
- Level 3: Level 2 AND T4_ROBUSTNESS >= 0.60 AND T5_ARTIFACT <= 0.20 AND T6_TEMPORAL >= 0.20.

Do NOT output action or STOP.
Do NOT request another test.
Return exactly one JSON object:
{"final_claim_level": <0|1|2|3>, "rationale": "<brief evidence-grounded explanation>"}
\end{lstlisting}

\subsection*{Actual JSON response acceptance and repair rules}
The displayed JSON objects are instructions in the exact prompts above.
The executable runner did \emph{not} enforce every scientific reasoning key
as a strict JSON Schema. The action field (an unseen available test or
\texttt{STOP}) had to be executable, and the final-judgment result had to
contain a valid level in \texttt{\{0,1,2,3\}}. By contrast, scientific
hypothesis, prediction, interpretation, and rationale fields were generally
normalized and checked \emph{softly}: absent or malformed fields were
recorded as reasoning-contract errors rather than invariably rejecting the
chosen action. Three generation attempts could be made, with an
\texttt{\_contract\_repair} element added to the JSON user payload on a
retry. The exact format-repair messages and accepted alias keys are
specified in the archived \texttt{common\_runner.py}, particularly
\texttt{call\_with\_retry}, \texttt{parse\_ordinary\_decision},
\texttt{parse\_scientific\_initial}, \texttt{parse\_scientific\_revision},
\texttt{parse\_scientific\_interpretation\_only}, and
\texttt{canonical\_final}. A separate copy of these actual parser functions
is retained in the research archive under \texttt{DataS3\_agent\_protocol/}.

In all cases, the user message was a serialized JSON payload containing
case context and the currently available evidence (and the test cards).
Only previously requested numerical tests appeared as revealed evidence.
The final payload canonicalized T1--T6 order; it did not expose the
hidden tests. The source manifest records exact prompt hashes and a
model-by-protocol audit sample. Archived historical JSON schema files
are included as provenance, but are \emph{not} presented as the executable
V7.23A validation contracts.

\subsection*{Runtime manifest and remaining provenance checks}
The Data S3 archive includes locked model names, a sample runtime
manifest for all 20 model--protocol conditions, the benchmark config,
and the candidate source. The samples establish prompt identity and
selected generation settings, but do not verify every installed package,
CUDA environment, immutable model-weight revision, or every attempted
model interaction. The archived raw SmallPC and Workstation run-result
ZIPs retain per-turn system/user texts, accepted actions, format-repair
attempts, and raw outputs; they are separate from this preprint.

%% file: sections/figure_legends.tex
\section*{Notes on the main figures}
\noindent\textbf{Figure~\ref{fig:study-design}. Overview of the study design and benchmark.} Four fungal recordings underwent deterministic waveform discovery and detector freezing to yield 69 source-pattern instances. Each source pattern was evaluated against the other three recordings (207 investigation cases). Six fixed computational tests were queried sequentially by Ordinary and Scientific agents; ten models completed 4,140 runs. The Scientific protocol additionally required explicit hypotheses, predictions, updates, and structured actions. Illustrative fungal images and waveform icons are provided for orientation and should not be interpreted as verified photographs or time-calibrated traces from the four benchmark files.
\par\medskip
\noindent\textbf{Figure~\ref{fig:casebank}. Fungal voltage and waveform illustrations with one archived evidence case.} (A) Voltage context and negative-polarity detections. (B) Shape-aligned source waveform examples. (C) Cross-recording target waveform illustrations. (D) Archived scores for one negative-polarity source pattern in a 50--100~$\mu$V band evaluated against another recording: T1=0.392, T2=1.000, T3=0.678, T4=0.751, T5=0.000, and T6=0.568 (all supportive; reference L3). The T3 criterion is $\geq0.65$. The specific membership of plotted waveforms in the archived frozen source-pattern and target event lists remains subject to verification against the original signal files and detector manifest; panel D does not prove that identity.
\par\medskip
\noindent\textbf{Figure~\ref{fig:rubric}. Deterministic evidence definitions and operational reference hierarchy.} T1 measures shape evidence in another recording ($\geq0.25$); T2 full-detector depletion in seven no-fungi controls ($\geq0.80$); T3 width and prominence consistency among shape-matched target events ($\geq0.65$); T4 source-detector perturbation robustness ($\geq0.60$); T5 tested artifact risk ($\leq0.20$); and T6 mean source/target occupancy across temporal bins ($\geq0.20$). The four levels follow a sequential rule: L0 if T1 fails, L1 if T1 passes but T2 or T3 fails, L2 if T1--T3 pass but any of T4--T6 fails, and L3 if all pass. Archived counts are 45, 37, 67, and 58, respectively. Reference levels are not verified biological categories.
\par\medskip
\noindent\textbf{Figure~\ref{fig:agreement}. Agreement with an operational reference for ten open-weight language models.} Ordinary and Scientific results across 207 cases per model and condition. Labels above each pair show Scientific-minus-Ordinary percentage-point differences. The vertical axis denotes agreement with the computational L0--L3 rubric, not correctness about fungal physiology. Source-pattern-aware 95\% confidence intervals are in Table~\ref{tab:main-agreement}.
\par\medskip
\noindent\textbf{Figure~\ref{fig:process}. Descriptive patterns in model responses to a structured scientific protocol.} The infographic groups observed effects as limited or adverse benefits, agreement gains without stronger evidence sufficiency, aligned agreement and evidence improvements, or near-ceiling performance. These are explanatory categories rather than data-derived clusters or a monotonic model-size trend. Actual mean test counts, early voluntary stops, reference identifiability, and structured failures are reported in Table~\ref{tab:process} and Figure~\ref{suppfig:model-process}.